%% file: main.tex
\documentclass{article} %
\usepackage{iclr2027_conference,times}
\iclrfinalcopy
\usepackage{booktabs,array,tabularx}
\usepackage{xcolor,colortbl}
\definecolor{MRInclude}{RGB}{46,117,96}
\definecolor{MRExclude}{RGB}{163,74,87}

\input{math_commands}

\usepackage{soul}
\usepackage{graphicx}
\usepackage{booktabs}
\usepackage{float}
\usepackage{overpic}
\usepackage{float}  %
\usepackage{subfloat}
\usepackage{stfloats} %
\usepackage[skip=0.5\baselineskip]{caption}
\usepackage{placeins}
\usepackage{bm}
\usepackage{amsmath}
\usepackage{booktabs}
\usepackage{multirow}
\usepackage{multicol}
\usepackage{enumitem}
\usepackage{subcaption}
\usepackage{threeparttable}
\usepackage{xspace}
\usepackage{amssymb}
\usepackage{color}
\usepackage[normalem]{ulem}
\usepackage{algorithmicx,algorithm}
\usepackage{algpseudocode}
\usepackage{algorithm,algpseudocode}
\usepackage{marvosym}   %
\usepackage{colortbl}   %
\usepackage{tcolorbox}  %
\tcbuselibrary{breakable}   %
\usepackage{wasysym}    %
\usepackage[figuresright]{rotating} %
\usepackage{fvextra}
\usepackage{url}
\usepackage{afterpage}
\usepackage{longtable,needspace}
\usepackage[hidelinks]{hyperref}
\hypersetup{linktoc=all,bookmarksnumbered=true}
\newcommand{\rev}[1]{#1}
\newcommand{\codeurl}{https://github.com/Pureeeee/MedResearch}

\usepackage{xspace}

\newcommand{\eg}{\emph{e.g.,}\xspace}


\begin{document}
\begin{sloppypar}   %
\title{MedResearch: A Screening-Guided Agent for Medical Deep Research}

\author{Chunze Yang$^{1}$, Qidong Liu$^{1,\text{\Letter}}$, Wenjie Zhao$^{1}$, Jiusong Ge$^{1}$, Di Zhang$^{1}$, Jiashuai Liu$^{1}$, \\
\textbf{Lei Wu$^{1}$, Junbo Lu$^{1}$, Ni Zhang$^{1}$, Xian Wu$^{2}$, Zeyu Gao$^{3}$, Chen Li$^{1,\text{\Letter}}$} \\
$^{1}$School of Computer Science and Technology, Xi'an Jiaotong University \\
$^{2}$Tencent Jarvis Lab \\
$^{3}$University of Cambridge \\
$^{\text{\Letter}}$Corresponding authors \\
\texttt{\{pureeeee,zhao\_wenjie,JiusongGe,dzhang,ljs1007599414,2216113083,} \\
\texttt{lujunbo\}@stu.xjtu.edu.cn} \\
\texttt{\{liuqidong,nizhang,cli\}@xjtu.edu.cn}, \texttt{kevinxwu@tencent.com} \\
\texttt{zg323@cam.ac.uk}
}

\maketitle

\begin{abstract}
Medical deep research collects evidence that meets predefined eligibility
criteria and synthesizes it into reports to support medical decision-making.
A well-supported report, however, does not ensure comprehensive coverage
of eligible evidence.
Task-trained methods require additional supervision, while training-free
methods reuse existing models but often use screening mainly to select
sources rather than guide subsequent actions.
Acting on screening judgments poses two challenges: exclusions may be
incorrect, and the amount of undiscovered eligible evidence is unknown.
To face these challenges, we introduce \textbf{MedResearch}, a training-free agent built around
\textbf{Screen-to-Steer}: screening judgments guide both evidence
retention and subsequent agent actions.
Its Protocol Reader reassesses first-pass exclusions with additional text
from the same source; Eligibility Memory preserves the resulting judgments
and search progress; and the Search Controller uses this state to direct
further retrieval, trigger one-shot recovery, or stop.
The retained evidence is then synthesized into a structured research report,
with all model weights kept frozen throughout execution.
Experiments on MetaSyn and CLEF show higher evidence-selection recall and
F1 than the evaluated RAG and deep research baselines, \rev{alongside
consistent gains in conclusion-direction alignment and expert-assessed
synthesis quality}.
Ablations and evidence-flow analysis further highlight the complementary
roles of reassessment, memory, and action control in collecting and
retaining evidence for synthesis.
Code is available at \url{\codeurl}.
\end{abstract}

\input{1Introduction}
\input{2Preliminary}

\input{3Method}

\input{4Experiment}
\input{5RelatedWork}
\input{6Conclusion}
\clearpage
\input{6AIUse}

\input{6OptionalStatements}

\bibliography{main}
\bibliographystyle{iclr2027_conference}

\input{7Appendix}

\end{sloppypar}
\end{document}

%% file: math_commands.tex
\usepackage{amsmath,amsfonts,bm}

\def\eqref#1{equation~\ref{#1}}

\def\1{\bm{1}}

\DeclareMathAlphabet{\mathsfit}{\encodingdefault}{\sfdefault}{m}{sl}
\SetMathAlphabet{\mathsfit}{bold}{\encodingdefault}{\sfdefault}{bx}{n}

%% file: 1Introduction.tex
\section{Introduction}

Medical deep research retrieves and synthesizes scientific evidence to
support clinical decisions and guide medical research~\citep{page2021prisma2020,wang2025trialmind}.
Given a medical question, predefined eligibility criteria, and a
searchable literature corpus, the task is to collect and retain evidence
that meets these criteria as comprehensively as possible, then synthesize
it into a research report~\citep{rethlefsen2021prismas}.
Automating this workflow draws on the multi-step search and synthesis
capabilities of general-purpose deep research~\citep{shao2024storm,du2025deepresearchbench}.
\textit{However, a well-supported report derived from general-purpose deep research does not imply comprehensive
coverage of eligible evidence}.
Evidence may be missed during retrieval or mistakenly excluded during
screening~\citep{xie2026metasyn}.
In medicine, omitting evidence of limited benefit or adverse effects
can lead to overstated treatment benefits or underestimated harms,
potentially misleading clinical decisions~\citep{eyding2010reboxetine}.

\begin{figure}[htbp]
    \centering
    \IfFileExists{figures/fig1.png}{%
        \includegraphics[width=\linewidth]{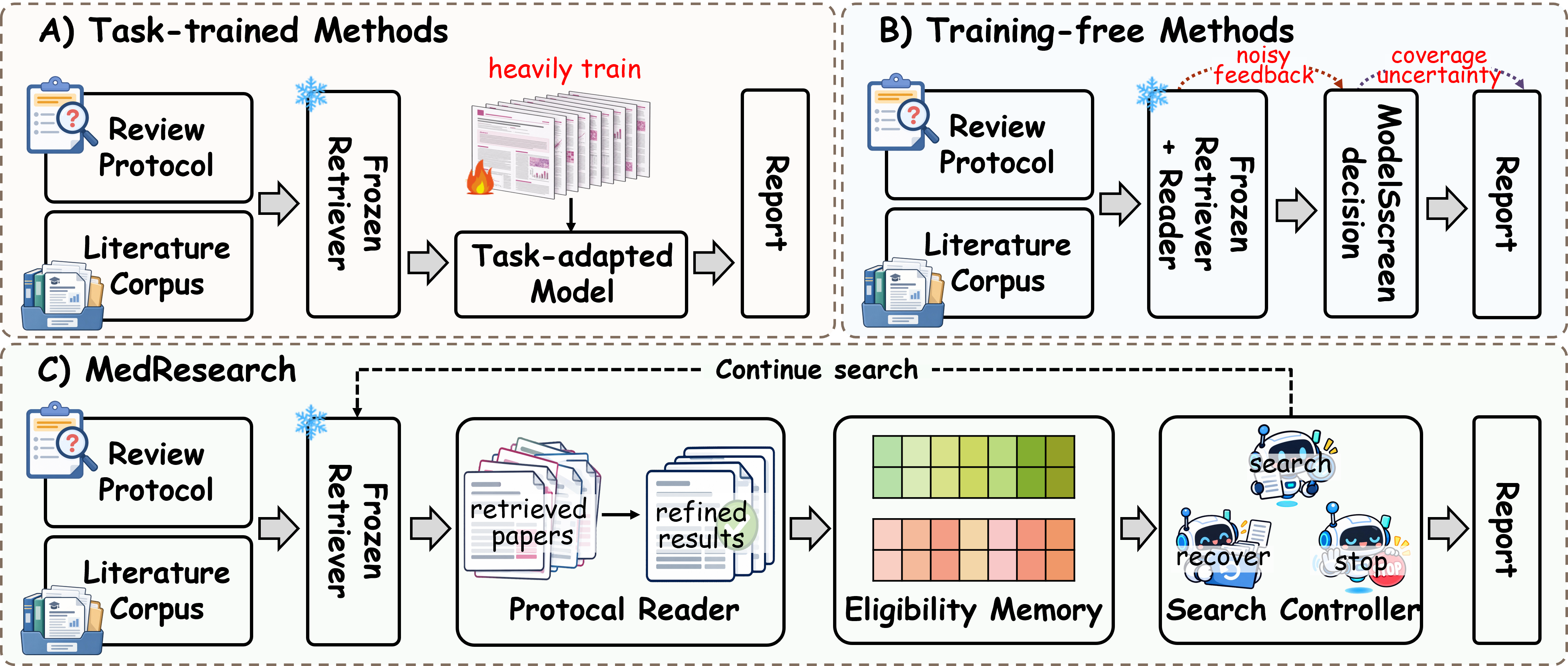}%
    }{%
        \fbox{%
            \begin{minipage}[c][2.8cm][c]{0.94\linewidth}
                \centering
                \textbf{Medical Deep Research}\\[0.6em]
                Task-trained \quad | \quad Training-free
                \quad | \quad MedResearch\\[0.4em]
                \small
                Two routes and our training-free agent
            \end{minipage}%
        }%
    }
    \caption{\textbf{Two routes to medical deep research.}
    MedResearch follows the training-free route.}
    \label{fig:task}
\end{figure}

Existing medical deep research approaches can be broadly grouped by whether
they require additional task-specific training, as shown in
Figure~\ref{fig:task}.
\textbf{(i) Task-trained methods}.
This thread of methods, \eg LEADS~\citep{wang2025leads},
MedCPT~\citep{jin2023medcpt}, and
Bio-SIEVE~\citep{robinson2023biosieve}, uses additional task-specific
training to acquire specialized capabilities for medical evidence
retrieval and screening. However, such approaches rely on substantial task-specific data and training, making them costly to build and less convenient to adapt when the target
domain or review workflow changes.
\textbf{(ii) Training-free methods}.
By contrast, methods such as TrialMind~\citep{wang2025trialmind} reuse
existing language models and retrieval tools, allowing new medical
questions and eligibility criteria to be supplied without updating model
parameters.
Recent agentic workflows such as ProtoMA~\citep{xie2026metasyn} and
MedSR-Copilot~\citep{huang2026medsrcopilot} further coordinate retrieval,
screening, and synthesis.
Yet existing agentic workflows use screening, which checks evidence
against eligibility criteria, mainly to decide what evidence to keep,
rather than to guide what the agent should do next, limiting how
evidence collection adapts to what has already been learned.

The limitations of training-free workflows motivate \textbf{Screen-to-Steer}: screening judgments should guide
both what evidence to keep and what the agent does next.
For a training-free medical deep research agent, this raises two challenges.
\textbf{(i) Noisy Feedback}.
Limited evidence can cause the agent to mistake missing information for
a failed eligibility criterion, so an incorrect exclusion may both discard
eligible evidence and misguide later actions~\citep{khraisha2024systematic,matsui2024screening}.
\textbf{(ii) Coverage Uncertainty}.
The agent only observes the evidence collected so far, not the full set
of eligible evidence~\citep{callaghan2020stopping}.
Thus, finding no new eligible evidence does not imply that collection is
complete: stopping may miss evidence, while continuing incurs additional
cost~\citep{boetje2024safe,callaghan2024robuststopping}.

We implement \textbf{Screen-to-Steer} as \textbf{MedResearch}, a
training-free medical deep research agent built on a frozen retriever
and language model.
To mitigate \textbf{Noisy Feedback}, its \textbf{Protocol Reader}
screens retrieved evidence and reassesses first-pass exclusions
with additional text from the same source when available.
\textbf{Eligibility Memory} preserves the final screening judgments
and search progress so they can guide subsequent actions.
To manage \textbf{Coverage Uncertainty}, the devised \textbf{Search Controller}
uses the screening history and number of new inclusions to direct
retrieval and choose continued search, one-shot recovery, or stopping.
During ordinary search, new candidates return to the reader, and
their screening results update the memory before the next action.
At termination, the agent then generates the retained evidence into a
structured research report and returns the supporting sources
and an execution trace.
Our contributions are threefold:
\begin{itemize}[leftmargin=*]

\item We introduce \textbf{Screen-to-Steer} for medical deep research,
where screening judgments guide both evidence selection and subsequent
agent actions, coupling exclusion reassessment with adaptive evidence
collection.

\item We instantiate this design as \textbf{MedResearch}, a training-free
medical deep research agent that integrates a \textbf{Protocol Reader},
\textbf{Eligibility Memory}, and \textbf{Search Controller} to connect
evidence screening with adaptive evidence collection and report synthesis.

\item We evaluate MedResearch on \textbf{MetaSyn} and \textbf{CLEF},
where it achieves higher \textbf{evidence-selection recall and F1} than
the evaluated general-purpose and medical deep research methods,
and fixed RAG baselines.
Report-level evaluation and component ablations further examine synthesis
quality and the contributions of the proposed design.

\end{itemize}

%% file: 2Preliminary.tex
\section{Problem Setup}
\label{sec:problem-setup}

We study \textbf{medical deep research}, where a system collects
scientific evidence under explicit medical eligibility criteria and
synthesizes the selected evidence into a research report.
Compared with general-purpose deep research, this setting makes
\textbf{which evidence is eligible and how comprehensively it is
collected} explicit parts of the task, rather than focusing only on
the final report.

Formally, let $p$ denote a medical research protocol and
$\mathcal D$ a searchable literature corpus.
The protocol specifies a medical question together with its inclusion
and exclusion criteria.
Given $(p,\mathcal D)$, the system retrieves a candidate set
$\mathcal C(p)\subseteq\mathcal D$ and screens these candidates to
produce a predicted eligible-evidence set
$\widehat{\mathcal G}(p)$:
\begin{equation}
    \widehat{\mathcal G}(p)
    \subseteq
    \mathcal C(p)
    \subseteq
    \mathcal D.
    \label{eq:retrieval-and-selection}
\end{equation}
Each paper in $\mathcal D$ is treated as one evidence record.
The goal of evidence collection is to retain eligible records as
comprehensively as possible while avoiding incorrect inclusions.

The system then synthesizes the selected evidence into a research report:$\widehat{\mathcal R}(p)$:
\begin{equation}
    \widehat{\mathcal R}(p)
    =
    \operatorname{Synthesize}
    \bigl(p,\widehat{\mathcal G}(p)\bigr).
    \label{eq:report-synthesis}
\end{equation}
Thus, medical deep research comprises two connected stages:
\textbf{evidence collection}, which determines the evidence base, and
\textbf{report synthesis}, which organizes that evidence into the final
research output.
Evidence collection may operate on a fixed candidate pool or acquire
additional candidates iteratively as research proceeds.

%% file: 3Method.tex
\section{MedResearch}
\label{sec:medsearch-stop}
\begin{figure}[htbp]
    \centering
    \IfFileExists{figures/fig2.pdf}{%
        \includegraphics[width=\linewidth]{figures/fig2.pdf}%
    }{%
        \IfFileExists{figures/fig2.png}{%
            \includegraphics[width=\linewidth]{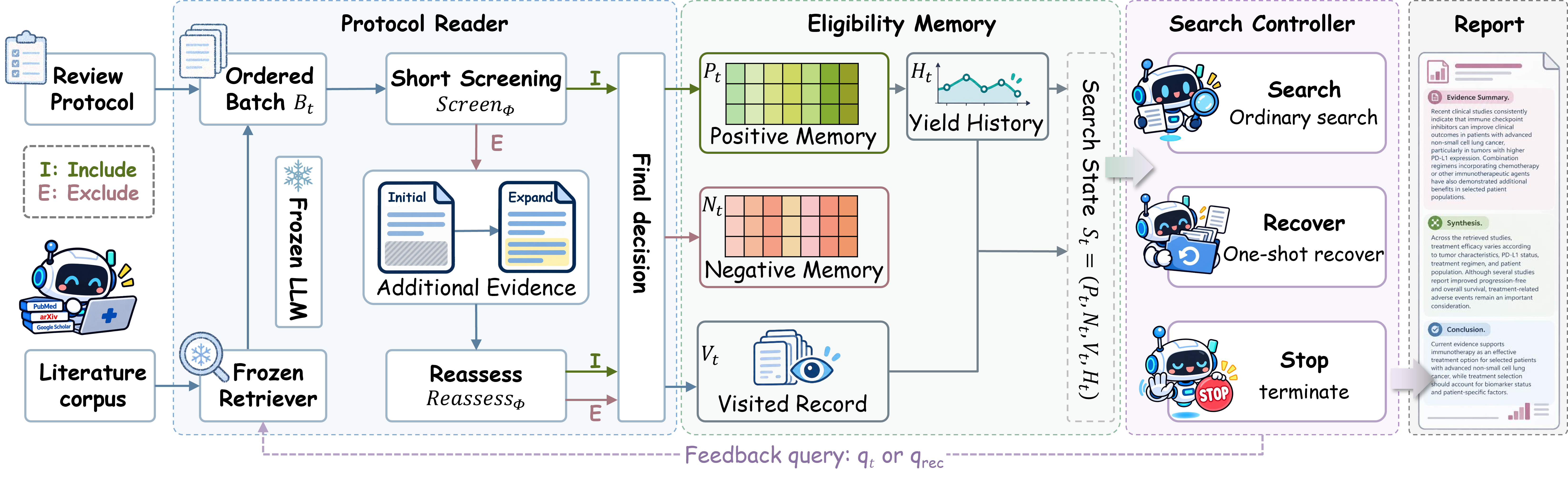}%
        }{%
            \fbox{%
                \begin{minipage}[c][2.1cm][c]{0.94\linewidth}
                    \centering\small
                    \textbf{MedResearch}\\[0.35em]
                    \textbf{Protocol Reader}
                    $\longrightarrow$
                    \textbf{Eligibility Memory}
                    $\longrightarrow$
                    \textbf{Search Controller}\\[0.25em]
                    New evidence returns to the reader until
                    evidence collection terminates.
                \end{minipage}%
            }%
        }%
    }
    \caption{\textbf{Overview of MedResearch.}
    The Protocol Reader produces screening judgments,
    Eligibility Memory stores them with search progress, and
    the Search Controller uses this state to select the next action.
    Ordinary search returns new candidates to the reader, closing the loop.
    \textcolor{MRInclude}{$\mathsf{I}$} and
    \textcolor{MRExclude}{$\mathsf{E}$} denote predicted
    \textsc{Include} and \textsc{Exclude} labels, respectively.}
    \label{fig:system}
\end{figure}

Given a medical research protocol $p$ and a searchable literature corpus
$\mathcal D$, \textbf{MedResearch} implements \textbf{Screen-to-Steer}
with a frozen retriever and language model.
The \textbf{Protocol Reader} first determines which retrieved evidence
should be retained.
Because limited text can lead to premature exclusions, it selectively
revisits excluded candidates with additional text from the same source when available.
The agent preserves these judgments so they can guide subsequent evidence
collection.
The \textbf{Eligibility Memory} records the reader's final inclusion and
exclusion judgments and tracks the progress of evidence collection.
The \textbf{Search Controller} uses this accumulated information to decide
what the agent should do next.
Further search returns new candidates to the Protocol Reader, whose
judgments update the memory before the next action is taken.
Together, these components realize \textbf{Screen-to-Steer}: screening
judgments determine both what evidence is retained and how subsequent
evidence collection proceeds.
At termination, the accumulated evidence forms
$\widehat{\mathcal G}(p)$ and is passed to report synthesis.
Figure~\ref{fig:system} summarizes the workflow.

\subsection{Protocol Reader}
\label{sec:protocol-reader}

Screening from limited text can produce unreliable exclusions when
information needed by the eligibility criteria has not yet been observed.
The \textbf{Protocol Reader} therefore refines screening judgments before
they guide later agent actions.
It first performs a short screening pass and then selectively reassesses
first-pass exclusions using additional text from the same source.
In detail, the reader is implemented by a frozen language model $L_\phi$, whose
parameters $\phi$ remain fixed throughout execution.
We denote the two operations by $\operatorname{Screen}_\phi$ and
$\operatorname{Reassess}_\phi$; both use the same underlying model
with distinct screening and reassessment instructions.

\noindent\textbf{Protocol-Guided Screening}.
Let $B$ denote an ordered batch of candidate records passed to the
reader, and let $d\in B$ denote an individual candidate.
For each $d$, the reader constructs an initial reading context
$x_d^s$ from its available abstract text and metadata.
The superscript $s$ denotes the initial screening pass.
Given the review protocol $p$, the reader produces one label
$\widehat y_d^s\in\{\mathsf{I},\mathsf{E}\}$ per candidate:
\begin{equation}
    \{\widehat y_d^s\}_{d\in B}
    =
    \operatorname{Screen}_\phi
    \bigl(p,\{x_d^s\}_{d\in B}\bigr).
    \label{eq:short-screen}
\end{equation}
Here, $\mathsf{I}$ (\textsc{Include}) marks a candidate for retention
as evidence, whereas $\mathsf{E}$ (\textsc{Exclude}) marks it for
exclusion based on the current reading context.
First-pass exclusions are revisited before the final screening decision.

\noindent\textbf{Exclusion Reassessment}.
To reduce premature exclusions, the reader revisits candidates
initially labeled \textsc{Exclude}.
These candidates form
$B_E=\{d\in B:\widehat y_d^s=\mathsf{E}\}$, retaining their order in $B$.
For each $d\in B_E$, the reader constructs the reassessment context
$x_d^l$ from the initial context and any further available abstract text.
The superscript $l$ denotes the expanded-context reassessment pass.
The same frozen model produces the reassessed labels:
\begin{equation}
    \{\widehat y_d^l\}_{d\in B_E}
    =
    \operatorname{Reassess}_\phi
    \bigl(p,\{x_d^l\}_{d\in B_E}\bigr).
    \label{eq:reassessment-pass}
\end{equation}
Initial inclusions remain unchanged, while initial exclusions take
their reassessed labels. Writing $\widehat y_d$ without a superscript
for the final reader decision, we have:
\begin{equation}
    \widehat y_d =
    \begin{cases}
        \mathsf{I},
        & \widehat y_d^s=\mathsf{I},\\
        \widehat y_d^l,
        & \widehat y_d^s=\mathsf{E}.
    \end{cases}
    \label{eq:reassess}
\end{equation}
An $\mathsf{E}\!\rightarrow\!\mathsf{I}$ transition withdraws the
initial exclusion, whereas $\mathsf{E}\!\rightarrow\!\mathsf{E}$
upholds it. The final labels are then used for record selection
and search-memory updates.

\subsection{Eligibility Memory}
\label{sec:eligibility-memory}

\noindent\textbf{Eligibility Memory} connects the Protocol Reader's final
screening judgments to subsequent agent actions.
It preserves positive and negative eligibility feedback in query memories
$P_t$ and $N_t$, containing records finally judged \textsc{Include} and
\textsc{Exclude}, respectively.
Together with search progress, these memories summarize what the agent has
learned from previously screened evidence and provide the state used by the
\textbf{Search Controller} to guide subsequent evidence collection.

\noindent\textbf{Memory Initialization}.
The initial batch $B_0$ is retrieved using the protocol-derived query,
ordered by retrieval rank, and processed by the \textbf{Protocol Reader}.
The selected evidence is retained for final output, while a fixed
top-ranked subset of $B_0$ is used to seed query memory.
Within this subset, retained inclusions populate $P_0$, and records
with final \textsc{Exclude} labels populate $N_0$.
All initial candidates are marked visited, $V_0=B_0$.
Detailed initial-selection and memory-seeding rules are provided
in \textbf{Appendix~\ref{app:initial-selection-rules}}.

\noindent\textbf{Memory Update}.
For each ordinary search round $t\geq1$, the new candidate batch $B_t$
first passes through the \textbf{Protocol Reader}.
For each record $d\in B_t$, let $\widehat y_d$ denote the reader's final
label after screening and any required reassessment.
New \textsc{Include} records are retained for final output and added to
positive memory $P_t$, while records that remain \textsc{Exclude} are
added to negative memory $N_t$.
Existing memory entries are retained across rounds.
An exclusion reversed by reassessment therefore contributes positive
rather than negative feedback.
In this way, each screening round updates the state that will guide the
agent's subsequent actions.

\noindent\textbf{Search Progress}.
Alongside screening judgments, the memory tracks what has already been
examined and how productive recent search has been.
The visited-record set $V_t$ starts with $V_0=B_0$ and grows with each
new batch, allowing retrieval to skip previously screened records.
For an ordinary batch $B_t$, the observed yield is:
\begin{equation}
    Y_t =
    \left|\{d\in B_t:\widehat y_d=\mathsf{I}\}\right|,
    \label{eq:observed-yield}
\end{equation}
where $\mathsf{I}$ denotes \textsc{Include}.
The yield history is
$H_t=(Y_1,\ldots,Y_t)$, with $H_0$ empty.

Together, the query memories, visited records, and yield history form the
search state:
\begin{equation}
    S_t=(P_t,N_t,V_t,H_t).
    \label{eq:search-state}
\end{equation}
This state links memory update to subsequent search:
$P_t$ and $N_t$ provide eligibility feedback for query construction,
$V_t$ prevents repeated retrieval, and $H_t$ summarizes recent search
progress.
The \textbf{Search Controller} then uses $S_t$ to determine the agent's
next action.

\subsection{Search Controller}
\label{sec:search-controller}

The \textbf{Protocol Reader} produces final screening judgments,
and \textbf{Eligibility Memory} combines them with search progress
to update the state $S_t$.
The \textbf{Search Controller} then applies a fixed, state-dependent
policy to choose \textsc{Search}, one-shot \textsc{Recover}, or
\textsc{Stop}.
After the initial candidates have been screened and memory has
established $S_0$, the controller starts the first ordinary search
if unseen candidates remain.

\noindent\textbf{Yield-Guided Actions}.
After ordinary round $t$, the controller uses the updated state $S_t$
to select the next action.
Here, $Y_t$ counts the new predicted inclusions in that round, and
$T_{\max}$ is the maximum number of ordinary search rounds.
If no unseen candidates remain, the controller selects \textsc{Stop}.
Otherwise, the controller applies the following yield-guided policy:
\begin{equation}
    a_t=
    \begin{cases}
        \text{\textsc{Recover}},
            & Y_t=0,\ t>1,\ P_t\neq\varnothing,\\
        \text{\textsc{Search}},
            & Y_t>0,\ t<T_{\max},\\
        \text{\textsc{Stop}},
            & \text{otherwise}.
    \end{cases}
    \label{eq:controller-policy}
\end{equation}
A zero yield in the first ordinary round stops collection immediately.
A later zero yield can trigger recovery when positive memory is
available, including at round $T_{\max}$.
A productive round continues search unless the round limit has
been reached, in which case the agent stops without recovery.
Observed yield measures search progress, not whether all eligible
evidence has been found.

\noindent\textbf{Memory-Guided Search}.
To execute ordinary search round $t$, the controller constructs a
query using the negative memory in the preceding state $S_{t-1}$.
Let $q_0$ be the unit-normalized base query vector derived from the
protocol, and $e(d)$ the retriever's unit-normalized document vector.
For a nonempty memory $F$, let
$\mu(F)=|F|^{-1}\sum_{d\in F}e(d)$, with
$\mu(\varnothing)=0$.
The updated query and candidate batch are then obtained as follows:
\begin{equation}
    q_t=\operatorname{norm}\!\left(q_0-\lambda\mu(N_{t-1})\right),
    \qquad
    B_t=\operatorname{Retrieve}\!\left(
        q_t,\mathcal D\setminus V_{t-1},b
    \right),
    \label{eq:ordinary-search}
\end{equation}
where $\operatorname{norm}(z)=z/\|z\|_2$,
$\lambda$ controls feedback strength, and $b$ is the maximum batch size.
The update follows vector-space relevance
feedback~\citep{salton1990feedback}, shifting the base query away
from the average representation of records judged ineligible.
Positive memory contributes to query construction only during recovery.
The \textbf{Protocol Reader} processes the retrieved batch, and
\textbf{Eligibility Memory} incorporates its final judgments and yield
to form $S_t$, which the controller uses to select the next action.

\noindent\textbf{One-Shot Recovery}.
When \textsc{Recover} is selected after round $t$, the controller
constructs a recovery query using both positive and negative memory:
\begin{equation}
    q_{\mathrm{rec}}=\operatorname{norm}\!\left(
        q_0+\lambda\mu(P_t)-\lambda\mu(N_t)
    \right).
    \label{eq:recovery-query}
\end{equation}
The retriever returns at most $b$ unseen candidates.
The \textbf{Protocol Reader} applies only short screening to this
terminal batch, and its predicted inclusions are retained for final
output.
Recovery performs no reassessment or query-memory update,
and no further search round follows.

The final evidence set $\widehat{\mathcal G}(p)$ combines the evidence
retained during initialization, the final inclusions from all ordinary
rounds, and any short-screen inclusions from recovery.
This output is accumulated separately from query memory and passed
to report synthesis.

%% file: 4Experiment.tex
\section{Experiments}
\label{sec:experiments}

\subsection{Setup}
\label{sec:experimental-setup}

\noindent\textbf{Benchmarks}.
We evaluate medical deep research on \textbf{MetaSyn}~\citep{xie2026metasyn}
and \textbf{CLEF TAR 2018}~\citep{kanoulas2018cleftar}.
MetaSyn evaluates evidence recovery against its reference inclusion set;
CLEF uses abstract-screen relevance.
We evaluate both Qwen and GPT on all 86 MetaSyn reviews and evaluate
Qwen on 30 CLEF reviews.
Each workflow selects evidence and produces a research report.
\textbf{Appendix~\ref{app:data-protocol}} describes the data and evaluation protocol.

\noindent\textbf{Baselines and Protocol}.
We compare seven baselines grouped by evidence
collection and synthesis.
\textbf{Fixed RAG baselines} include BM25-RAG, using
BM25~\citep{robertson2009bm25}, Dense-RAG, and MA-RAG.
\textbf{General-purpose deep research methods} include GPT-R
(GPT Researcher) and OpenDR (Open Deep Research), following the
MetaSyn comparison~\citep{xie2026metasyn}.
\textbf{Medical deep research methods} include
ProtoMA~\citep{xie2026metasyn} and
MedSR-Copilot~\citep{huang2026medsrcopilot} in its adapted configuration.
\textbf{Appendix~\ref{app:baselines}} details their settings and adaptations.

\noindent\textbf{Implementation Details}.
MedResearch pairs the frozen MA-Retriever~\citep{xie2026metasyn}
with \textbf{Qwen3.6-35B-A3B-FP8} or \textbf{GPT-5.6 Sol}
(\texttt{xhigh}) on MetaSyn; CLEF uses Qwen.
Local Qwen uses vLLM 0.19.0, while GPT inference is accessed
remotely. The same Qwen checkpoint separately evaluates reports
from both generation backbones.
All model weights remain fixed during execution.
We retrieve up to 200 initial candidates, seed query memory from the
first 40, and run at most five ordinary search rounds with 10 candidates
per batch. The controller can trigger one terminal recovery batch.
The default feedback weight is $\lambda=0.5$.
Screening and reassessment expose up to 500 and 2,000 abstract
characters, respectively.
\textbf{Appendix~\ref{app:implementation}} gives the full configuration.

\noindent\textbf{Evaluation Metrics}.
We report seven review-macro metrics in three groups.
\textbf{Evidence selection} comprises inclusion precision (Inc.P), recall
(Inc.R), and F1 (Inc.F1).
\textbf{Retrieval and retention} comprises candidate recall (Cand.R)
and the fraction of retrieved reference evidence retained in the output
(Ret.).
\textbf{Report synthesis} comprises conclusion-direction accuracy (Dir.A)
and reference-finding coverage (Insights)~\citep{xie2026metasyn}.
All main-table scores are percentages.
\textbf{Appendix~\ref{app:metric-definitions}} defines the metrics and aggregation;
\textbf{Appendix~\ref{app:original-metrics}} reports structure quality (SQ) and
criteria consistency; \textbf{Appendix~\ref{app:candidate-classification}}
reports balanced accuracy, NPV, and candidate F1.

\subsection{Main Results}
\label{sec:main-results}

\begin{table}[!t]
\centering

\caption{\textbf{Medical deep research on MetaSyn.}
Results with Qwen3.6-35B-A3B-FP8 and GPT-5.6 Sol (\texttt{xhigh});
all metrics are higher-is-better.}
\label{tab:main-backbones}

\begingroup
\definecolor{MSSBand}{RGB}{243,245,247}
\definecolor{MSSOurs}{RGB}{235,245,249}
\setlength{\tabcolsep}{2.5pt}
\renewcommand{\arraystretch}{1.12}
\fontsize{9}{11}\selectfont

\begin{tabularx}{\linewidth}{@{}l*{7}{>{\raggedleft\arraybackslash}X}@{}}
\toprule
& \multicolumn{3}{c}{\textbf{Evidence Selection}}
& \multicolumn{2}{c}{\textbf{Retrieval / Retention}}
& \multicolumn{2}{c}{\textbf{Report Synthesis}} \\
\cmidrule(lr){2-4}
\cmidrule(lr){5-6}
\cmidrule(lr){7-8}

\textbf{Method}
& Inc.P & Inc.R & Inc.F1
& Cand.R & Ret.
& Dir.A & Insights \\
\midrule

\rowcolor{MSSBand}
\multicolumn{8}{l}{\rule{0pt}{12pt}
\textbf{(a) MetaSyn / Qwen3.6-35B-A3B-FP8}\quad 86 reviews} \\
\addlinespace[2pt]

BM25-RAG
& 55.49 & 43.96 & 43.44
& 74.85 & 57.03
& \underline{58.14} & 30.63 \\

Dense-RAG
& \textbf{63.74} & 48.76 & \underline{51.01}
& 86.61 & 55.32
& 53.49 & \textbf{34.65} \\

MA-RAG
& \underline{63.22} & \underline{50.01} & 50.87
& \underline{91.71} & 52.64
& \underline{58.14} & 34.19 \\

GPT-R
& 53.74 & 30.73 & 35.79
& 60.75 & 49.27
& 47.67 & 19.30 \\

OpenDR
& 28.93 & 28.32 & 25.91
& 73.07 & 36.27
& 53.49 & \underline{34.38} \\

ProtoMA
& 57.40 & 39.03 & 41.95
& 59.21 & \underline{65.11}
& 46.51 & 31.09 \\

MedSR-Copilot
& 59.79 & 33.86 & 38.50
& 83.30 & 41.91
& 54.65 & 24.88 \\

\addlinespace[1pt]
\rowcolor{MSSOurs}
\textbf{MedResearch}
& 62.53 & \textbf{75.77} & \textbf{65.45}
& \textbf{93.17} & \textbf{80.54}
& \textbf{65.12} & 30.70 \\
\midrule

\addlinespace[0pt]
\rowcolor{MSSBand}
\multicolumn{8}{l}{\rule{0pt}{12pt}
\textbf{(b) MetaSyn / GPT-5.6 Sol (xhigh)}\quad 86 reviews} \\
\addlinespace[2pt]

BM25-RAG
& 58.81 & 51.16 & 48.61
& 74.55 & \underline{68.02}
& 40.70 & 25.88 \\

Dense-RAG
& 62.82 & 55.65 & 51.60
& 86.45 & 62.38
& \underline{45.35} & 24.71 \\

MA-RAG
& 55.30 & \underline{58.77} & 50.97
& \underline{91.61} & 62.49
& \underline{45.35} & \underline{26.59} \\

GPT-R
& \textbf{83.24} & 50.13 & \underline{57.52}
& 75.90 & 64.17
& 44.19 & \underline{26.59} \\

OpenDR
& 62.51 & 39.04 & 41.07
& 78.64 & 48.98
& 41.86 & 21.41 \\

ProtoMA
& 67.35 & 40.95 & 46.37
& 67.25 & 60.56
& 43.02 & 25.48 \\

MedSR-Copilot
& 54.35 & 26.62 & 31.38
& 84.38 & 31.99
& 39.53 & 18.35 \\

\addlinespace[1pt]
\rowcolor{MSSOurs}
\textbf{MedResearch}
& \underline{74.65} & \textbf{67.37} & \textbf{67.07}
& \textbf{93.04} & \textbf{72.23}
& \textbf{47.67} & \textbf{28.24} \\

\bottomrule
\end{tabularx}
\endgroup

\par\vspace{1pt}
{\raggedright\fontsize{7.7}{9.2}\selectfont
Values are percentages.
\textbf{Bold}/\underline{underline}: best/second-best per block, including ties.
Metric definitions appear in \textbf{Appendix~\ref{app:metric-definitions}}\rev{; paired 95\% bootstrap CIs and evaluator audits appear in \textbf{Appendix~\ref{app:paired-cis-audits}}}.
\par}

\vspace{8pt}

\caption{\textbf{Medical deep research on CLEF with Qwen.}
Evidence selection uses the abstract-screen relevance endpoint.}
\label{tab:clef-main}

\begingroup
\definecolor{MSSBand}{RGB}{243,245,247}
\definecolor{MSSOurs}{RGB}{235,245,249}
\setlength{\tabcolsep}{2.5pt}
\renewcommand{\arraystretch}{1.12}
\fontsize{9}{11}\selectfont

\begin{tabularx}{\linewidth}{@{}l*{7}{>{\raggedleft\arraybackslash}X}@{}}
\toprule
& \multicolumn{3}{c}{\textbf{Evidence Selection}}
& \multicolumn{2}{c}{\textbf{Retrieval / Retention}}
& \multicolumn{2}{c}{\textbf{Report Synthesis}} \\
\cmidrule(lr){2-4}
\cmidrule(lr){5-6}
\cmidrule(lr){7-8}

\textbf{Method}
& Inc.P & Inc.R & Inc.F1
& Cand.R & Ret.
& Dir.A & Insights \\
\midrule

\rowcolor{MSSBand}
\multicolumn{8}{l}{\rule{0pt}{12pt}
\textbf{CLEF / Qwen}\quad 30 reviews} \\
\addlinespace[2pt]

BM25-RAG
& 66.03 & 20.72 & 27.71
& 50.19 & 41.34
& 46.67 & 29.33 \\

Dense-RAG
& \underline{68.13} & \underline{24.28} & \underline{31.25}
& \textbf{63.69} & 43.14
& 46.67 & 34.00 \\

MA-RAG
& \textbf{71.33} & 23.97 & 30.59
& 60.65 & 39.82
& 33.33 & \textbf{39.33} \\

GPT-R
& 54.57 & 13.05 & 18.54
& 28.73 & 47.74
& 50.00 & 26.00 \\

OpenDR
& 24.48 & 8.42 & 11.09
& 31.04 & 22.23
& 40.00 & 18.00 \\

ProtoMA
& 49.76 & 11.59 & 16.00
& 21.47 & \underline{53.98}
& 43.33 & 30.00 \\

MedSR-Copilot
& 67.35 & 14.70 & 21.99
& 55.93 & 27.21
& \underline{53.33} & 35.33 \\

\addlinespace[1pt]
\rowcolor{MSSOurs}
\textbf{MedResearch}
& 58.26 & \textbf{42.91} & \textbf{44.05}
& \underline{62.31} & \textbf{68.45}
& \textbf{56.67} & \underline{38.67} \\

\bottomrule
\end{tabularx}
\endgroup

\par\vspace{1pt}
{\raggedright\fontsize{7.7}{9.2}\selectfont
Values are percentages.
\textbf{Bold}/\underline{underline}: best/second-best per block, including ties.
Metric definitions appear in \textbf{Appendix~\ref{app:metric-definitions}}\rev{; paired 95\% bootstrap CIs and complementary full-text recall appear in \textbf{Appendix~\ref{app:paired-cis-audits}}}.
\par}
\end{table}

\noindent\textbf{Overall Comparison on MetaSyn}.
Table~\ref{tab:main-backbones} shows that \textbf{MedResearch achieves
the highest evidence-selection recall and F1 under both backbones},
with F1 gains of 14.44 and 9.55 percentage points over the strongest
baselines in the Qwen and GPT settings, respectively.
It combines broad retrieval coverage with strong retention of eligible
evidence.
With Qwen, MA-RAG retrieves most reference evidence, yet much
of it does not reach its final output.
MedResearch achieves comparable candidate coverage while raising
retention from 52.64\% to 80.54\%, turning more of the retrieved evidence
into the final evidence base.
With GPT, MedResearch combines the highest candidate recall and retention
with the second-highest precision, yielding the strongest F1.
The advantage extends across fixed RAG, general-purpose deep research,
and medical deep research baselines.
This pattern aligns with Screen-to-Steer: candidate screening guides
continued evidence collection, so the workflow addresses both finding
eligible evidence and preserving it for synthesis.

\phantomsection
\noindent\textbf{Overall Comparison on CLEF}.
\label{sec:clef-results}
Table~\ref{tab:clef-main} highlights the importance of retaining evidence
after retrieval.
Dense-RAG achieves the highest candidate recall, but MedResearch obtains
higher final recall and F1, improving F1 by 12.80 percentage points.
The distinction lies in what happens after candidates are found:
MedResearch retains 68.45\% of retrieved reference evidence, compared with
43.14\% for Dense-RAG, despite their similar candidate coverage.
ProtoMA provides a complementary contrast: its relatively strong retention
among baselines is accompanied by limited candidate coverage, restricting
final evidence recovery.
MedResearch combines competitive coverage with the strongest retention,
producing the best final evidence-selection F1.
These results reinforce the motivation for exclusion reassessment and
history-guided collection: retrieving a relevant candidate is only useful
when the workflow also recognizes and preserves it as eligible evidence.

\noindent\textbf{Report Synthesis}.
\textbf{MedResearch achieves the highest conclusion-direction accuracy
in all three evaluation settings}, extending its strong evidence-selection
performance to the final report.
Direction accuracy measures alignment with the reference conclusion,
while insight coverage measures coverage of reference findings.
MedResearch leads both measures on MetaSyn with GPT and ranks second in
insight coverage on CLEF, where it also leads in direction accuracy.
These results show that the workflow supports both evidence recovery and
reporting medically relevant conclusions.
This is central to medical deep research: collected evidence must be
retained and synthesized into an informative account of the medical question.
\textbf{Appendix~\ref{app:original-metrics}} reports structure quality (SQ)
and criteria consistency; \textbf{Appendix~\ref{app:candidate-classification}}
reports balanced accuracy, NPV, and candidate F1.
\rev{Across Tables~\ref{tab:main-backbones}--\ref{tab:clef-main}, all 21/21 paired baseline $\Delta$Inc.F1 95\% bootstrap CIs exceed zero (Holm $p \le 0.00092$); against Dense-RAG, blinded two-expert grading of 40 paired reports ($3.92$ vs.\ $3.77$, $p = 0.0164$; 86.25\% direction agreement with Qwen, $\kappa = 0.718$), GPT-6.1 evaluation across 232 reports ($+12.79$ points on MetaSyn Dir.A), and unclipped MetaSyn synthesis ($33.02\%$ vs.\ $32.09\%$ Insights) further corroborate report-level gains (\textbf{Appendix~\ref{app:paired-cis-audits}}), while \textbf{Appendix~\ref{app:comparability-ledger}} details cross-method exposure and token budgets.}

\begin{figure}[t]
    \centering

    \begin{minipage}[t]{0.485\linewidth}
        \centering
        \includegraphics[width=\linewidth]
        {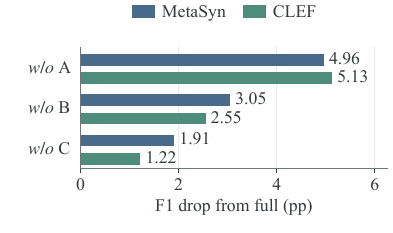}
        \vspace{-2pt}

        {\small\textbf{(a)} Component ablations}
    \end{minipage}
    \hfill
    \begin{minipage}[t]{0.485\linewidth}
        \centering
        \includegraphics[width=\linewidth]
        {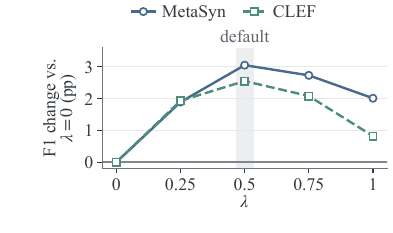}
        \vspace{-2pt}

        {\small\textbf{(b)} Feedback-weight sensitivity}
    \end{minipage}

\caption{\textbf{Component ablations and feedback sensitivity with Qwen.}
(a) F1 drop from full system. (b) F1 change from $\lambda=0$.
Values are percentage-point differences on MetaSyn and CLEF.}
    \label{fig:ablation-sensitivity}
\end{figure}

\subsection{Component Ablations}
\label{sec:component-ablations}

We remove exclusion reassessment (\textbf{\textit{w/o} A}), Eligibility Memory
(\textbf{\textit{w/o} B}), and the Search Controller (\textbf{\textit{w/o} C}) individually
(Figure~\ref{fig:ablation-sensitivity}(a)).
\textbf{All three removals lower F1 on both datasets.}
Removing reassessment causes the largest decline, showing the value of revisiting
potential exclusions before they affect retention and feedback.
Removing memory weakens the use of prior judgments in later search,
while removing the controller eliminates progress-based action selection
even when reassessment and memory are retained.
Together, the three components revise exclusions, preserve feedback,
and control subsequent actions.
This coupling turns local screening judgments into trajectory-level search decisions
through persistent eligibility feedback across subsequent search rounds.
\textbf{Appendix~\ref{app:full-ablation}} reports all eight configurations.

\rev{\noindent\textbf{Controlled Reassessment Attribution}.
On the frozen 200-document initial pool (search disabled), selective reassessment ($500\!\rightarrow\!2{,}000$ characters: 74.97\%/42.30\% recall, 65.07\%/43.68\% F1 on MetaSyn/CLEF) outperforms single-pass 500-character screening (61.08\%/39.09\% F1), single-pass 2,000-character screening (63.51\%/42.75\% F1), repeated $500\!\rightarrow\!500$ screening without added text (63.16\%/42.22\% F1), and equal-budget 500-character voting (60.09\%/37.00\% F1), while raising recall even when capped per review below single-pass 2,000-character token cost.
Repeating the initial 500 characters accounts for 54\%--58\% of the recall gain and characters 500--2,000 for 42\%--46\%; beyond this fixed-retrieval reader, coupling reassessed labels with Eligibility Memory yields ${\sim}3\times$ larger F1 gains than memory alone while the Search Controller retains $>97\%$ of five-round recall at lower cost (\textbf{Appendices~\ref{app:reader-attribution}--\ref{app:controller-trajectory}}).}

\begin{figure}[!t]
    \centering

    \IfFileExists{figures/evidence_fate.pdf}{%
        \includegraphics[width=\linewidth]{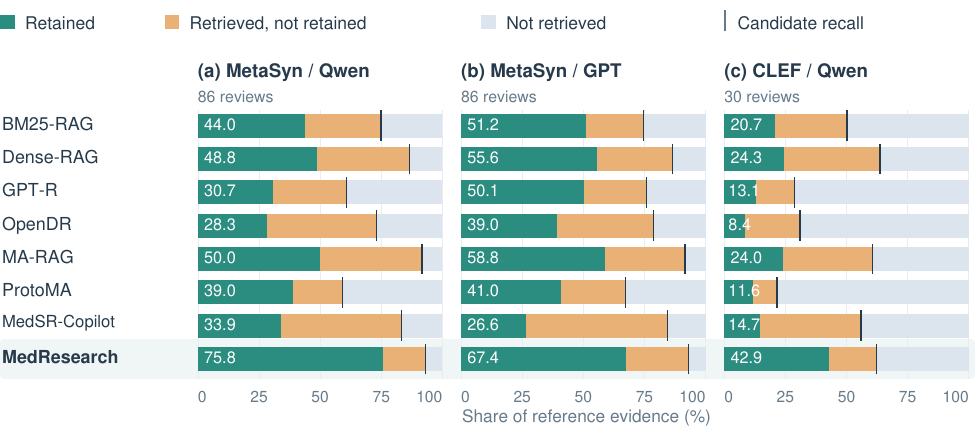}%
    }{%
        \includegraphics[width=\linewidth]{figures/evidence_fate.png}%
    }

    \vspace{-2pt}

    \caption{\textbf{Where reference evidence is lost.}
    Bars partition the reference set into retained evidence,
    retrieved but unretained evidence, and unretrieved evidence.
    The vertical tick marks candidate recall.}
    \label{fig:evidence-fate}
\end{figure}

\subsection{Hyperparameter Sensitivity}
\label{sec:hyperparameter-sensitivity}
We vary the query-feedback weight $\lambda$ on MetaSyn and CLEF
(Figure~\ref{fig:ablation-sensitivity}(b)).
At $\lambda=0$, screening history does not alter the query direction;
small weights provide only limited adaptation.
\textbf{Moderate feedback performs best}: $\lambda=0.5$ gives the highest
F1 on both datasets, with $0.75$ close behind.
Strong negative feedback can also suppress useful evidence that shares
features with excluded records. The decline at $\lambda=1$ is consistent
with giving local screening judgments too much influence over the
protocol-derived query.
The results favor refining, rather than overwhelming, the original query.
\textbf{Appendix~\ref{app:sensitivity}} provides the five settings.

\subsection{Visualization Analysis}
\label{sec:visualization}
\label{sec:interpretability}

\noindent\textbf{Evidence Retrieval and Retention}.
Figure~\ref{fig:evidence-fate} separates missing evidence into retrieval
misses and post-retrieval losses.
On MetaSyn with Qwen and on CLEF, MedResearch's retrieved-but-unretained
segment is substantially smaller than those of MA-RAG and Dense-RAG,
respectively, despite similar candidate coverage.
The benefit is therefore visible not only in finding evidence but in
preserving what has already been found---the objective of reassessing
first-pass exclusions.
With GPT, the comparison against GPT-R also shows broader candidate
coverage. These distinct patterns connect the final recall gains to
both retrieval and retention.
This stage-wise view reveals where evidence is lost before report generation.

\begin{figure}[!t]
    \centering

    \IfFileExists{figures/case_trace.pdf}{%
        \includegraphics[width=\linewidth]{figures/case_trace.pdf}%
    }{%
        \includegraphics[width=\linewidth]{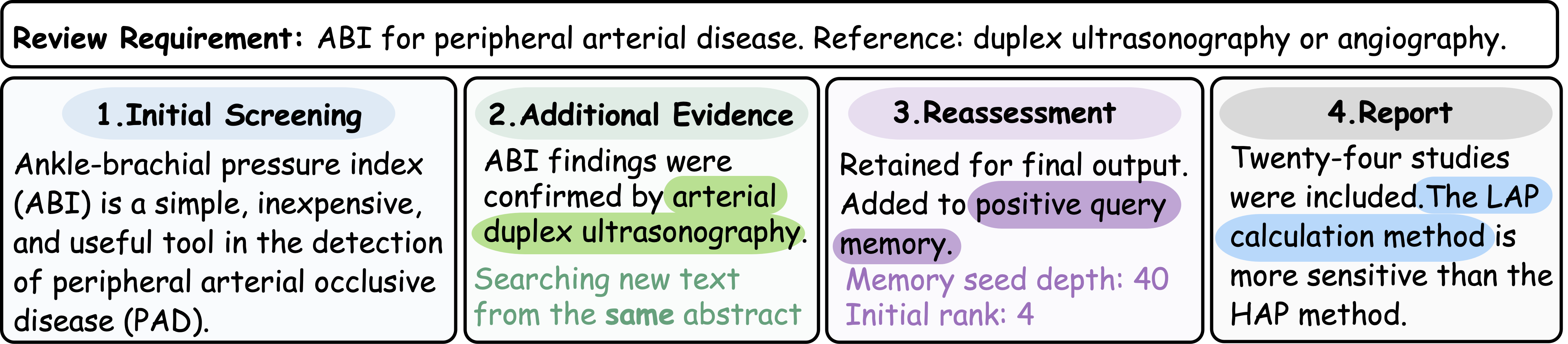}%
    }

    \vspace{-2pt}

    \caption{\textbf{Screen-to-Steer in a recorded case.}
    Additional evidence reverses an initial exclusion, updates eligibility
    memory, and connects the retained evidence \rev{(where ``Twenty-four studies'' in Panel~4 reflects the 24 \emph{retained abstract-stage candidates} prior to full-text review in \texttt{CD010680})} to the final report.}
    \label{fig:case-trace}
\end{figure}

\noindent\textbf{A Screening-to-Action Example}.
Figure~\ref{fig:case-trace} follows a reference-positive CLEF record.
Additional text states that ankle-brachial index (ABI) findings were
confirmed by arterial duplex ultrasonography, and the reader revises
\textsc{Exclude} to \textsc{Include}.
The record is retained for output and enters positive query memory
because it lies within the initial seed.
The agent then examines 10 new candidates and stops at zero new inclusions.
This sequence shows how a revised screening judgment enters the state
used for subsequent actions.
It also illustrates how screening decisions persist beyond the current record.
\rev{In CLEF (\eg \texttt{CD010680}, 24 records), retained outputs denote \emph{retained abstract-stage candidates} for scoping prior to paywalled full-text review, complementing MedResearch's highest recall (57.33\%) on official full-text inclusion labels (\textbf{Appendices~\ref{app:paired-cis-audits}} and~\textbf{\ref{app:trajectory-case}}).}
\textbf{Appendix~\ref{app:trajectory-case}} gives the case details.

%% file: 5RelatedWork.tex
\section{Related Work}

\noindent\textbf{General Deep Research Methods}.
Retrieval-augmented generation (RAG) grounds language models in external evidence through retrieval~\citep{lewis2020rag}. Building on this paradigm, recent deep research agents perform iterative information seeking and evidence synthesis over multiple retrieval rounds. ReAct~\citep{yao2023react} interleaves reasoning with external actions, while STORM~\citep{shao2024storm} organizes multi-perspective retrieval to support long-form report generation. More recent benchmarks, such as DeepResearch Bench~\citep{du2025deepresearchbench}, evaluate research agents in terms of both report quality and citation-supported information gathering. These methods demonstrate the effectiveness of agentic retrieval for open-ended research tasks, but they primarily emphasize the quality and factual grounding of the final synthesis. In contrast, medical evidence synthesis additionally requires high-recall evidence collection, where missing protocol-eligible studies may directly affect downstream conclusions.

\noindent\textbf{Medical Deep Research Methods}.
Medical deep research requires domain-specific retrieval, eligibility screening, evidence extraction, and synthesis under explicit review protocols. Prior work has addressed individual components, including biomedical retrieval with MedCPT~\citep{jin2023medcpt} and automated systematic-review screening with Bio-SIEVE~\citep{robinson2023biosieve}. More integrated systems, such as LEADS~\citep{wang2025leads} and TrialMind~\citep{wang2025trialmind}, combine retrieval, eligibility assessment, and structured evidence extraction, while recent agentic frameworks including MetaSyn's ProtoMA~\citep{xie2026metasyn} and MedSR-Copilot~\citep{huang2026medsrcopilot} further support protocol-oriented screening, extraction, meta-analysis, and evidence synthesis. Despite these advances, existing systems largely treat screening as a downstream processing stage rather than persistent feedback for controlling subsequent search. MedResearch instead couples reassessment of first-pass exclusions with persistent eligibility memory, allowing previous screening decisions to guide subsequent retrieval, recovery, and termination. This forms a unified retrieval--screening loop without requiring online human eligibility labels or task-specific retrieval-model updates.

%% file: 6Conclusion.tex
\section{Conclusion}
\label{sec:conclusion}

We presented \textbf{MedResearch}, a training-free medical deep research
agent built around \textbf{Screen-to-Steer}.
By connecting exclusion reassessment, persistent screening memory, and
action selection, the agent uses its accumulated judgments to guide
evidence collection and retain sources for report synthesis.
Experiments on MetaSyn and CLEF show higher evidence-selection recall
and F1 than the evaluated baselines, \rev{driving consistent improvements in
conclusion-direction alignment and expert-assessed synthesis quality}.
Evidence-flow analysis further shows that retrieval coverage alone is
insufficient: retaining eligible evidence through screening is essential
to the final synthesis.
The retained sources and execution trace also make evidence collection
inspectable, linking the report's evidence base to the screening decisions
and search actions that produced it.
More broadly, the results highlight screening history as a reusable
control signal, linking what an agent has learned from evidence to
what it does next.

%% file: 6AIUse.tex
\section*{AI Use Statement}

The research question and core method were formulated by the authors.
We used ChatGPT and Codex to assist with implementing and executing
author-designed experiments, providing feedback on implementation and
experimental procedures, revising and translating manuscript text,
searching and organizing literature, interpreting and presenting results,
and preparing LaTeX and scientific figures.
The authors made the final methodological and reporting decisions.
Separately, language models are components of the evaluated systems,
performing evidence screening, exclusion reassessment, and report synthesis.
Language-model-assisted evaluation is also used to extract and assess
report content against benchmark references, as described in
Section~\ref{sec:experimental-setup} and
Appendix~\ref{app:judge-protocol}.
The authors take responsibility for the final text, code, experimental
claims, and visual artifacts, including material prepared with AI assistance.

%% file: 6OptionalStatements.tex
\section*{Ethics Statement}

MedResearch is intended to assist medical evidence research, not to provide
clinical advice or replace expert review.
Missed eligible evidence, incorrect inclusions, and errors in generated
reports can affect downstream conclusions. Reports and selected sources
therefore require expert assessment before clinical or policy use.
The reported benchmark evaluations concern evidence selection and report
assessment; they do not constitute prospective clinical validation.

\section*{Reproducibility Statement}

Section~\ref{sec:medsearch-stop} describes the screening, memory, and control
procedure. Appendix~\ref{app:data-protocol} details the benchmark settings,
Appendix~\ref{app:implementation} presents the execution configuration,
and Appendix~\ref{app:metric-definitions} defines the evaluation measures.
Additional quantitative results and the complete component comparison are
provided in Appendices~\ref{app:supplementary-evaluation}
and~\ref{app:full-ablation}, respectively.
The code repository is linked in the abstract.

%% file: 7Appendix.tex
\clearpage
\appendix
\numberwithin{table}{section}
\numberwithin{figure}{section}
\numberwithin{equation}{section}
\ifdefined\theHtable
\renewcommand{\theHtable}{appendix.\Alph{section}.\arabic{table}}
\fi
\ifdefined\theHfigure
\renewcommand{\theHfigure}{appendix.\Alph{section}.\arabic{figure}}
\fi
\ifdefined\theHequation
\renewcommand{\theHequation}{appendix.\Alph{section}.\arabic{equation}}
\fi
\definecolor{MSSBand}{RGB}{243,245,247}
\definecolor{MSSOurs}{RGB}{235,245,249}
\definecolor{MSSAbOurs}{RGB}{235,245,249}

\begingroup
\raggedbottom
\setlength{\LTpre}{6pt}
\setlength{\LTpost}{5pt}

\pdfbookmark[0]{Supplementary Material}{medresearch.supplement}
\section*{Supplementary Material}
\label{app:contents}
This supplement covers datasets, implementation, evaluation, complete
results, component analysis, and the Reader and report templates.

\noindent\textbf{Contents}\hfill\textbf{Page}\par
\begingroup
\normalsize
\setlength{\parskip}{1.5pt}
\newcommand{\MRContentsLine}[3]{%
  \noindent\hspace*{#1}%
  \hyperref[#2]{\makebox[2.8em][l]{\ref*{#2}}#3}%
  \nobreak\leaders\hbox{\kern.15em.\kern.15em}\hfill\nobreak
  \hyperref[#2]{\makebox[2em][r]{\pageref*{#2}}}\par}
\vspace{4pt}
{\bfseries\MRContentsLine{0pt}{app:data-protocol}{Datasets and Evaluation Protocol}}
\MRContentsLine{1.25em}{app:cohorts}{Benchmarks and Cohorts}
\MRContentsLine{1.25em}{app:metasyn-details}{MetaSyn: Protocols and a Shared Literature Corpus}
\MRContentsLine{1.25em}{app:clef-details}{CLEF TAR 2018: Review-Specific Screening Pools}
\MRContentsLine{1.25em}{app:data-roles}{Evidence Selection and Report Evaluation}
\vspace{4pt}
{\bfseries\MRContentsLine{0pt}{app:implementation}{Implementation Details}}
\MRContentsLine{1.25em}{app:baselines}{Baseline Methods and Their Execution Interfaces}
\MRContentsLine{1.25em}{app:model-config}{Models and Runtime}
\MRContentsLine{1.25em}{app:execution-details}{Execution Configuration}
\MRContentsLine{1.25em}{app:reader-details}{Protocol Reader and Initial Selection}
\MRContentsLine{1.25em}{app:controller-details}{Eligibility Memory and Search Control}
\MRContentsLine{1.25em}{app:report-synthesis}{Report Synthesis}
\vspace{4pt}
{\bfseries\MRContentsLine{0pt}{app:metric-definitions}{Evaluation Metrics}}
\MRContentsLine{1.25em}{app:selection-metric-definitions}{Evidence Selection and Alternative Scores}
\MRContentsLine{1.25em}{app:retrieval-retention}{Retrieval and Retention}
\MRContentsLine{1.25em}{app:candidate-metric-definitions}{Candidate-Level Screening Quality}
\MRContentsLine{1.25em}{app:judge-protocol}{Report Evaluation}
\MRContentsLine{1.25em}{app:effective-n}{Aggregation}
\vspace{4pt}
{\bfseries\MRContentsLine{0pt}{app:supplementary-evaluation}{Extended Quantitative Results}}
\MRContentsLine{1.25em}{app:original-metrics}{Complete Report Evaluation}
\MRContentsLine{1.25em}{app:alternative-scores}{Alternative Evidence-Selection Scores}
\MRContentsLine{1.25em}{app:candidate-classification}{Candidate-Level Screening Quality}
{\MRContentsLine{1.25em}{app:paired-cis-audits}{Paired Confidence Intervals, Audits, and CLEF Endpoints}}
{\MRContentsLine{1.25em}{app:comparability-ledger}{Cross-Method Comparability and Inference Cost Ledger}}
\vspace{4pt}
{\bfseries\MRContentsLine{0pt}{app:ablations}{Component Ablations and Sensitivity}}
\MRContentsLine{1.25em}{app:full-ablation}{Complete Component Matrix}
\MRContentsLine{1.25em}{app:sensitivity}{Feedback-Weight Sensitivity}
{\MRContentsLine{1.25em}{app:reader-attribution}{Controlled Reassessment Attribution and Fixed-Retrieval Baseline}}
{\MRContentsLine{1.25em}{app:controller-trajectory}{Search Controller Trajectory and Stopping Analysis}}
\vspace{4pt}
{\bfseries\MRContentsLine{0pt}{app:qualitative}{Qualitative Screen-to-Steer Example}}
\vspace{4pt}
{\bfseries\MRContentsLine{0pt}{app:prompt-templates}{Reader and Report Templates}}
\MRContentsLine{1.25em}{app:prompt-initial}{P1: Initial Screening}
\MRContentsLine{1.25em}{app:prompt-reassessment}{P2: Exclusion Reassessment}
\MRContentsLine{1.25em}{app:prompt-metasyn}{P3: MetaSyn Common Report}
\MRContentsLine{1.25em}{app:prompt-clef}{P4: CLEF Common Report}
\endgroup

\clearpage
\Needspace{7\baselineskip}
\section{Datasets and Evaluation Protocol}
\label{app:data-protocol}
\label{app:datasets}

\Needspace{6\baselineskip}
\subsection{Benchmarks and Cohorts}
\label{app:cohorts}

The evaluation comprises two evidence-discovery settings: a shared scientific
literature corpus in MetaSyn and review-specific candidate pools in CLEF TAR
2018. Table~\ref{tab:appendix-cohorts} gives the study cohorts. Both MetaSyn
backbones are evaluated on 86 reviews; the CLEF evaluation contains 30 reviews.

\begin{table}[H]
\centering\small
\caption{\textbf{Evaluation Cohorts}. Qwen denotes Qwen3.6-35B-A3B-FP8.}
\label{tab:appendix-cohorts}
\begin{tabularx}{\linewidth}{@{}llr>{\raggedright\arraybackslash}X@{}}
\toprule
Dataset & Generation backbone & Reviews & Evidence-selection endpoint \\
\midrule
MetaSyn & Qwen & 86 & Reference inclusion set \\
MetaSyn & GPT-5.6 Sol (\texttt{xhigh}) & 86 & Reference inclusion set \\
CLEF & Qwen & 30 & Abstract-screen relevance \\
\bottomrule
\end{tabularx}
\end{table}

\Needspace{6\baselineskip}
\subsection{MetaSyn: Protocols and a Shared Literature Corpus}
\label{app:metasyn-details}

MetaSyn is built from 422 expert-curated meta-analysis articles from Nature
Portfolio journals. Its construction records research questions,
eligibility criteria, published included-study lists, and synthesis targets;
these fields are checked against the source articles and supplements.
The released split contains 336 training instances and 86 test instances,
with a shared corpus of 140,585 PubMed-linked article records~\citep{xie2026metasyn}.
We use the 86-instance evaluation split with each generation backbone.

\noindent\textbf{Task Inputs and Reference Evidence}.
The input question is accompanied by Population, Intervention or Exposure,
Comparison, and Outcome fields, together with available eligibility and
search metadata. The reference set consists of corpus records linked to
entries in the source review's included-study list. Thus, recovery is scored
at the article-record level. The same article may support more than one
review, and one underlying study may have several reports.
The public test split contains 1,677 review--article links covering
1,649 distinct linked articles, with 19.5 linked articles per review on
average~\citep{xie2026metasyn}.

\noindent\textbf{Evidence Access}.
The released corpus exposes titles, abstracts, publication metadata, and
stable record identifiers; some records also have available full-text
sections. MedResearch's reading procedure uses the abstract-based contexts
described in Appendix~\ref{app:reader-details}.
Source-review records are excluded from candidate retrieval, while the
linked study reports remain eligible for discovery.
The source review supplies the offline reference evidence and report targets.

\Needspace{6\baselineskip}
\subsection{CLEF TAR 2018: Review-Specific Screening Pools}
\label{app:clef-details}

CLEF TAR 2018 targets technologically assisted reviews in empirical medicine,
with a focus on diagnostic test accuracy. Its new test collection comprises
30 Cochrane reviews. The track distinguishes collection-wide retrieval from
screening documents returned by an expert Boolean search~\citep{kanoulas2018cleftar}.
Our experiments use the latter, review-specific candidate-pool setting.

Each topic supplies a review identifier, research information, and a list of
PubMed records. Protocol information describes requirements such as the
population, index test, target condition, reference standard, and study
design. These fields are mapped to the same question-and-criteria interface
used for MetaSyn. Retrieval and screening operate within the topic's frozen
pool, preserving the association between each candidate and its record ID.

The evidence-selection endpoint is abstract-screen relevance. In the CLEF
annotation scheme, records relevant at this stage include reports that warrant
full-text assessment, including some subsequently excluded at full-text
review. This differs from final-content inclusion~\citep{kanoulas2018cleftar}.
The label is therefore used consistently as the reference target for the
CLEF precision, recall, and F1 results.

\Needspace{6\baselineskip}
\subsection{Evidence Selection and Report Evaluation}
\label{app:data-roles}
\label{app:corpus-access}

For each review, the system receives the question, eligibility criteria,
and searchable corpus. It exposes candidates, selects records, and produces
a report supported by the selected evidence. Record IDs connect candidate
exposure, final selections, and reference membership.
The evaluator measures final evidence recovery separately from candidate
coverage and report content.

MetaSyn supplies both record-level inclusion targets and review-level
synthesis fields. For CLEF, report assessment pairs the topic's
evidence-selection labels with review-level criteria and reference findings,
extending the screening evaluation to generated synthesis.
The same set of eight compared methods is retained in every reported block.

\Needspace{7\baselineskip}
\section{Implementation Details}
\label{app:implementation}
\label{app:implementation-details}

\Needspace{6\baselineskip}
\subsection{Baseline Methods and Their Execution Interfaces}
\label{app:baselines}
The baselines span fixed-pool RAG, general-purpose deep research, and medical
deep research. Their distinctions concern how candidates are acquired and
how eligibility is assessed.

For every method, evidence selection produces a complete, explicit set of
selected record IDs before report generation. Evidence-selection metrics are
computed directly from these selected-ID sets, independently of the generated
report. The selected set is then frozen and passed to the report-generation
stage; report text is not used to recover, complete, or modify the selection.

\noindent\textbf{BM25-RAG}.
The sparse baseline ranks article titles and abstracts using BM25 lexical
matching against the protocol-derived query. A fixed ranked pool is then
passed to the language model for evidence selection, which returns the
complete selected-ID set used for evaluation and subsequent report
generation. It provides a lexical retrieval reference for the three
fixed-RAG variants~\citep{robertson2009bm25,xie2026metasyn}.

\noindent\textbf{Dense-RAG}.
This variant substitutes the general-purpose BGE-large-en-v1.5 dense
retriever for lexical retrieval. Query and document representations supply
semantic similarity scores, while candidate presentation and evidence
selection follow the same fixed-pool procedure. The comparison with BM25-RAG
therefore examines a different retrieval representation within the same
workflow family~\citep{xie2026metasyn}.

\noindent\textbf{MA-RAG}.
MA-RAG uses MetaSyn's MA-Retriever, a BGE-based retriever trained on structured
review queries and included-article pairs. It provides a medically relevant,
protocol-oriented candidate ranking to the fixed-RAG selector. The retriever
is reused without additional training in these runs.
MedResearch uses the same retrieval tool within its
screening-memory-control loop~\citep{xie2026metasyn}.

\noindent\textbf{GPT-R}.
GPT Researcher builds a research plan, issues queries, gathers source
material, and assesses candidate evidence through its multi-step research
workflow. Its evidence-selection stage returns the complete selected-ID set
before report generation~\citep{xie2026metasyn}.

\noindent\textbf{OpenDR}.
Open Deep Research organizes research through supervisor and researcher
stages. Researchers search and inspect evidence, and their findings are
combined to determine the selected evidence set. The complete selected-ID
set is recorded before report generation, providing a general-purpose
multi-step deep-research baseline~\citep{xie2026metasyn}.

\noindent\textbf{ProtoMA}.
ProtoMA is the protocol-oriented pipeline released with MetaSyn. It forms
eligibility criteria, generates several PI/ECO-conditioned queries, merges
and deduplicates their retrieved candidates, and screens them in batches.
Its screening stage produces the selected-ID set used for evaluation and
subsequent synthesis~\citep{xie2026metasyn}.

\noindent\textbf{MedSR-Copilot}.
The original framework follows a PRISMA-aligned sequence of retrieval,
coarse-to-fine screening, data extraction, risk-of-bias assessment, and
synthesis~\citep{huang2026medsrcopilot}.
For this evaluation, we use its query-generation and evidence-selection
stages, including hierarchical screening, context filtering, and final
candidate ranking. Available titles and abstracts supply the screening
context, and the resulting selected-ID set is fixed before report generation.

\Needspace{6\baselineskip}
\subsection{Models and Runtime}
\label{app:model-config}

The Qwen generator and report evaluator use
\path{Qwen/Qwen3.6-35B-A3B-FP8}. The local Reader uses vLLM with
\texttt{temperature=0}, \texttt{top\_p=1}, \texttt{n=1}, and
\texttt{enable\_thinking=false}. Output limits are 768 tokens for initial
screening and 2,048 for reassessment.

GPT generation uses \texttt{gpt-5.6-sol} with
\texttt{reasoning\_effort=xhigh}. Qwen-specific decoding settings apply
only to local Qwen calls.

\Needspace{6\baselineskip}
\subsection{Execution Configuration}
\label{app:execution-details}

Table~\ref{tab:execution-parameters} separates candidate acquisition,
query-memory initialization, and Reader-call sizes. The initial retrieval
contains up to 200 records, all of which are screened. Only the top-ranked
40 records can seed query memory; this prefix does not limit the evidence
retained for the final output. Later retrieval operates on unseen records
in batches of at most ten.

\begin{table}[H]
\centering\small
\caption{\textbf{MedResearch Execution Configuration}.}
\label{tab:execution-parameters}
\begin{tabularx}{0.92\linewidth}{@{}Xll@{}}
\toprule
Setting & Symbol & Value \\
\midrule
Initial retrieval depth & $K_0$ & $\min(200,|\mathcal D|)$ \\
Initial memory-seeding depth & $s$ & 40 \\
Ordinary / recovery batch size & $b$ & 10 \\
Maximum ordinary search rounds & $T_{\max}$ & 5 \\
Feedback weight & $\lambda$ & 0.5 \\
Initial screening request & --- & up to 25 records \\
Ordinary / recovery request & --- & up to 10 records \\
Initial evidence view & --- & first 500 abstract characters \\
Reassessment context limit & --- & up to 2,000 characters \\
\bottomrule
\end{tabularx}
\end{table}

The five-round limit counts ordinary search rounds after initialization.
A triggered recovery is one additional terminal batch. Initial Reader calls
process at most 25 candidates at a time; search and recovery calls process
at most ten. These call-level limits are distinct from the size of the
initial candidate pool.

\Needspace{6\baselineskip}
\subsection{Protocol Reader and Initial Selection}
\label{app:reader-details}
\label{app:initial-selection-rules}

\noindent\textbf{Reading Contexts}.
Initial screening presents metadata and the first 500 available abstract
characters. Only first-pass \textsc{Exclude} records are reassessed,
using the base context and available characters 500--2,000 from the
same abstract. With no further text, reassessment still runs with an
empty \texttt{Additional evidence:} field. It neither requests full text
nor supplies inferred content. Initial \textsc{Include} decisions remain
unchanged; reassessed exclusions take their second-pass labels.
\rev{As quantified in Appendix~\ref{app:reader-attribution}, revisiting first-pass exclusions even without added text overturns conservative batch exclusions (+7.58 and +4.77 recall points on MetaSyn and CLEF), motivating reassessment when \texttt{Additional evidence:} is empty.}

For MetaSyn, reassessment uses available abstract characters 500--2,000
when present.

\noindent\textbf{Initial Selection}.
A predicted initial inclusion is removed when both years are parseable and
its publication year exceeds the protocol's search-end year by more than
one. Missing or unparseable years leave the decision unchanged, and there
is no lower-year bound. The check applies only to initial admission;
ordinary search uses final Reader labels and recovery uses short-pass labels.

\Needspace{6\baselineskip}
\subsection{Eligibility Memory and Search Control}
\label{app:controller-details}

The initial retrieval order determines the memory-seeding prefix.
Retained inclusions in that prefix enter positive memory, and final Reader
exclusions enter negative memory. Initial inclusions removed by the year
rule enter neither memory. Every initially screened record is marked as
visited, including records outside the seed prefix.

In an ordinary round, first-pass exclusions are reassessed before their
labels update memory. New final inclusions are retained for output and
added to positive memory; final exclusions are added to negative memory.
The visited set prevents repeated acquisition, and the new-inclusion count
summarizes that round's observed yield. Negative memory steers ordinary
queries away from the mean representation of excluded records. Positive
memory contributes to the query only in recovery.

The controller starts the first ordinary search when unseen records remain.
A productive batch permits another ordinary search until the five-round
limit. A zero yield in the first ordinary batch stops collection directly.
A later zero can trigger one recovery batch, including at the ordinary-round
limit, whereas a productive final ordinary round stops without recovery.
Recovery combines positive and negative feedback, short-screens the returned
batch, adds its inclusions to the output, and terminates without another
query-memory update. Candidate-pool exhaustion also ends collection.

\Needspace{6\baselineskip}
\subsection{Report Synthesis}
\label{app:report-synthesis}

Report generation is separated from evidence selection for all compared
methods. Each method first produces a complete selected-ID set, on which all
evidence-selection, candidate-recall, and retention metrics are computed.
This set is then frozen before synthesis.

For report evaluation, the frozen selected records are supplied to the
common report-generation procedure together with the review protocol. The
report generator can neither add, remove, nor relabel selected studies, and
the generated report is not used to reconstruct the selected-ID set.
Consequently, differences in evidence-selection metrics reflect the records
selected by each method rather than whether those records are explicitly
mentioned in the generated report.

Each selected abstract is limited to 1,200 characters. Reports follow eight
sections: Abstract, Introduction, Methods, Results, Key Findings, Discussion,
Conclusion, and Limitations, and are instructed to remain under 1,800 words.
Appendix~\ref{app:trajectory-case} gives a selection-to-report example.
\rev{Appendix~\ref{app:paired-cis-audits} examines how removing the 1,200-character synthesis limit affects insight coverage and direction accuracy.}

\Needspace{7\baselineskip}
\section{Evaluation Metrics}
\label{app:metric-definitions}
\label{app:metrics}

\Needspace{6\baselineskip}
\subsection{Evidence Selection and Alternative Scores}
\label{app:selection-metric-definitions}

For a review, let $G$ denote the reference set and $L$ the deduplicated
predicted inclusion list after record matching. Define
$\mathrm{TP}=|G\cap L|$, $\mathrm{FP}=|L\setminus G|$, and
$\mathrm{FN}=|G\setminus L|$. Identifiable output entries are matched to corpus IDs; unmatched entries
receive no reference-membership credit and remain in the precision denominator.
We use
\begin{align*}
 P&=\frac{\mathrm{TP}}{\mathrm{TP}+\mathrm{FP}}, &
 R&=\frac{\mathrm{TP}}{\mathrm{TP}+\mathrm{FN}}, &
 F_1&=\frac{2\mathrm{TP}}{2\mathrm{TP}+\mathrm{FP}+\mathrm{FN}}.
\end{align*}
The released inclusion-metric convention assigns zero when a required
denominator is zero~\citep{xie2026metasyn}.

The supplementary scores change the balance between missed evidence and
incorrect inclusions:
\begin{equation}
F_{\beta}=\frac{(1+\beta^2)\mathrm{TP}}
{(1+\beta^2)\mathrm{TP}+\beta^2\mathrm{FN}+\mathrm{FP}},
\qquad
J=\frac{\mathrm{TP}}{\mathrm{TP}+\mathrm{FP}+\mathrm{FN}}.
\label{eq:app-alternative-scores}
\end{equation}
$F_2$ gives greater weight to recall, $F_{0.5}$ gives greater weight to
precision, and Jaccard measures overlap between the predicted and reference
sets. They are computed per review before aggregation.

\Needspace{6\baselineskip}
\subsection{Retrieval and Retention}
\label{app:retrieval-retention}

Let $C$ be the set of unique records exposed to the workflow and
$G_C=G\cap C$. Candidate recall is $|G_C|/|G|$; retention is
$|G\cap L|/|G_C|$ whenever the retrieved reference set is nonempty.
These quantities describe distinct stages: entering the visible candidate
pool and surviving selection into the final evidence set.

The evidence-fate visualization partitions the reference set into retained,
retrieved-but-unretained, and unretrieved records. Their per-review shares
are $|G\cap L|/|G|$, $|G_C\setminus L|/|G|$, and
$|G\setminus C|/|G|$, respectively. This makes post-retrieval omissions
visible alongside search misses. The bar segments are averaged shares of
the reference set; the separate conditional-retention score uses retrieved
reference records as its denominator.

\Needspace{13\baselineskip}
\subsection{Candidate-Level Screening Quality}
\label{app:candidate-metric-definitions}

Candidate-level diagnostics use the final inclusion decision restricted to
$C$. Let $\mathrm{FP}_c$ be selected nonreference records in $C$,
$\mathrm{FN}_c=|G_C|-\mathrm{TP}$, and
$\mathrm{TN}_c=|C|-|G_C|-\mathrm{FP}_c$. The reported diagnostics are
\begin{align*}
\mathrm{BA}&=\frac{1}{2}\left(
\frac{\mathrm{TP}}{\mathrm{TP}+\mathrm{FN}_c}+
\frac{\mathrm{TN}_c}{\mathrm{TN}_c+\mathrm{FP}_c}\right),\\
\mathrm{NPV}&=\frac{\mathrm{TN}_c}{\mathrm{TN}_c+\mathrm{FN}_c},\qquad
\mathrm{Cand.F1}=\frac{2\mathrm{TP}}
{2\mathrm{TP}+\mathrm{FP}_c+\mathrm{FN}_c}.
\end{align*}
Balanced accuracy gives equal weight to reference-positive sensitivity and
reference-negative specificity. NPV describes the composition of the rejected
candidate set. Candidate F1 measures positive-class selection within the
exposed pool. Final-output F1 additionally accounts for reference evidence
that never entered that pool.

\Needspace{6\baselineskip}
\subsection{Report Evaluation}
\label{app:judge-protocol}

All five report measures are evaluated with the Qwen checkpoint in
Appendix~\ref{app:model-config}, including GPT-generated reports.

\noindent\textbf{Criteria Consistency}.
The evaluator extracts inclusion/exclusion criteria verbatim from the report
and compares them with \texttt{inclusion\_criteria}/\texttt{exclusion\_criteria}.
Reference criteria are split on semicolons. Matching uses
\path{sentence-transformers/paraphrase-multilingual-mpnet-base-v2}.
For normalized reference and extracted criterion embeddings, soft recall
averages the maximum cosine similarity for each reference criterion;
soft precision reverses the two sets. Their harmonic mean gives Inc.C or
Exc.C. Matching is many-to-one rather than a one-to-one assignment.

\noindent\textbf{Conclusion Direction and Findings}.
The extracted direction must be \texttt{Positive}, \texttt{Negative}, or
\texttt{Mixed}; Dir.A measures exact agreement with \texttt{Effect\_Direction}.
Insights compares extracted report statements with \texttt{Key\_Insights}.
The rubric assigns 1.0 for complete coverage, 0.8 for most findings
(at least 75\%), 0.6 for 50--74\%, 0.4 for 25--49\%, 0.2 for fewer
than 25\%, and 0 for no coverage.

\par
\noindent\textbf{Report Structure}.
SQ uses a 1--5 rubric: 1 indicates missing sections and disorganization;
2 indicates major omissions despite some sections; 3 indicates the main
sections are present; 4 indicates complete, ordered sections describing
search, selection, and synthesis; 5 additionally includes detailed search,
eligibility, quality assessment, and PRISMA-style reporting elements.
This is an organization score rather than a clinical-correctness or
citation-support assessment.

\noindent\textbf{Reference Construction}.
MetaSyn uses its released reference fields. CLEF criteria come from the
protocol XML; reference findings come from the review PubMed abstract's
\texttt{main\_results} and \texttt{authors\_conclusions}. Eligibility
criteria are task inputs; reference directions and findings are used only
for offline assessment.
\rev{To audit automated report scoring, Appendix~\ref{app:paired-cis-audits} reports blinded two-expert human grading across 40 paired reports, cross-evaluator scoring with GPT-6.1 across 232 reports, and complementary two-stage CLEF evaluation.}

\Needspace{6\baselineskip}
\subsection{Aggregation}
\label{app:effective-n}

Execution cohorts contain 86 reviews for each MetaSyn backbone and 30 for
CLEF. Each metric is macro-averaged over its valid evaluation records.
Metrics with unavailable reference fields are omitted from that metric's
valid set; an empty extracted criterion/insight list receives zero when the
applicable reference exists and the evaluator defines that case as zero.
For valid direction-reference set $\mathcal V$, the accuracy is
\begin{equation}
    \mathrm{Dir.A}=\frac{100}{|\mathcal V|}
    \sum_{i\in\mathcal V}\mathbb{1}[\widehat c_i=c_i].
    \label{eq:app-direction-accuracy}
\end{equation}
The valid direction-reference counts are 86 for MetaSyn/Qwen, 86 for
MetaSyn/GPT, and 30 for CLEF.
Inclusion-criteria consistency uses 84 valid MetaSyn/Qwen references.
Other report fields use their metric-specific valid records.
Tables show percentages except SQ, with the best value in bold and the
second distinct value underlined, including ties.

\clearpage
\section{Extended Quantitative Results}
\label{app:supplementary-evaluation}
\label{app:complete-results}

The supplementary results cover report quality, alternative evidence-selection
scores, and candidate-level screening\rev{, followed by paired confidence intervals, evaluator and full-text audits, and cross-method cost ledgers}.

\Needspace{6\baselineskip}
\subsection{Complete Report Evaluation}
\label{app:original-metrics}

Table~\ref{tab:report-metrics-complete} evaluates generated reports along
five complementary dimensions. Inclusion- and exclusion-criteria consistency
measure agreement with the reference protocol, while direction accuracy and
insight coverage assess the conclusions and findings reported. Structure
quality captures organization. Together, these measures connect the selected
evidence to the resulting synthesis. Definitions appear in
Appendix~\ref{app:judge-protocol}.

\begingroup
\small
\setlength{\tabcolsep}{3.2pt}
\renewcommand{\arraystretch}{1.10}
\begin{longtable}{@{}>{\raggedright\arraybackslash}p{0.31\linewidth}*{5}{>{\raggedleft\arraybackslash}p{\dimexpr(1.00\linewidth-0.31\linewidth-10\tabcolsep)/5\relax}}@{}}
\caption{\textbf{Complete Report-Level Evaluation}.}\label{tab:report-metrics-complete}\\
\toprule
\textbf{Method} & Inc.C & Exc.C & Dir.A & Insights & SQ \\
\midrule
\endfirsthead
\caption[]{\textbf{Complete Report-Level Evaluation} (continued).}\\
\toprule
\textbf{Method} & Inc.C & Exc.C & Dir.A & Insights & SQ \\
\midrule
\endhead
\midrule
\multicolumn{6}{r}{\footnotesize Continued on next page.}\\
\endfoot
\bottomrule
\endlastfoot

\rowcolor{MSSBand}
\multicolumn{6}{l}{
\rule{0pt}{12pt}
\textbf{(a) MetaSyn / Qwen3.6-35B-A3B-FP8}\quad 86 reviews
} \\*
\addlinespace[2pt]

BM25-RAG
& 57.20
& 44.21
& \underline{58.14}
& 30.63
& 3.6047 \\

Dense-RAG
& 58.33
& 44.31
& 53.49
& \textbf{34.65}
& 3.6860 \\

MA-RAG
& 55.31
& 44.13
& \underline{58.14}
& 34.19
& 3.6395 \\

GPT-R
& 51.85
& 45.95
& 47.67
& 19.30
& 3.4302 \\

OpenDR
& 53.51
& 48.52
& 53.49
& \underline{34.38}
& 3.8140 \\

ProtoMA
& 54.71
& 47.22
& 46.51
& 31.09
& 3.8256 \\

MedSR-Copilot
& \underline{75.91}
& \underline{73.23}
& 54.65
& 24.88
& \underline{3.8372} \\

\addlinespace[1pt]
\rowcolor{MSSOurs}
\textbf{MedResearch}
& \textbf{77.88}
& \textbf{78.37}
& \textbf{65.12}
& 30.70
& \textbf{3.9070} \\

\addlinespace[4pt]
\rowcolor{MSSBand}
\multicolumn{6}{l}{
\rule{0pt}{12pt}
\textbf{(b) MetaSyn / GPT-5.6 Sol (xhigh)}\quad 86 reviews
} \\*
\addlinespace[2pt]

BM25-RAG
& 84.23
& \textbf{87.66}
& 40.70
& 25.88
& 3.1728 \\

Dense-RAG
& 82.96
& 86.77
& \underline{45.35}
& 24.71
& 3.1529 \\

MA-RAG
& \underline{84.59}
& 86.43
& \underline{45.35}
& \underline{26.59}
& 3.1585 \\

GPT-R
& 83.81
& 86.76
& 44.19
& \underline{26.59}
& \textbf{3.3012} \\

OpenDR
& \textbf{84.62}
& 84.56
& 41.86
& 21.41
& 3.0976 \\

ProtoMA
& 83.47
& 86.11
& 43.02
& 25.48
& 3.0723 \\

MedSR-Copilot
& 83.11
& 86.92
& 39.53
& 18.35
& 3.1294 \\

\addlinespace[1pt]
\rowcolor{MSSOurs}
\textbf{MedResearch}
& \underline{84.59}
& \underline{87.18}
& \textbf{47.67}
& \textbf{28.24}
& \underline{3.2000} \\

\addlinespace[4pt]
\rowcolor{MSSBand}
\multicolumn{6}{l}{
\rule{0pt}{12pt}
\textbf{(c) CLEF / Qwen}\quad 30 reviews
} \\*
\addlinespace[2pt]

BM25-RAG
& 74.12
& 61.45
& 46.67
& 29.33
& \underline{3.9333} \\

Dense-RAG
& \textbf{76.12}
& 61.59
& 46.67
& 34.00
& \underline{3.9333} \\

MA-RAG
& \underline{76.09}
& \textbf{63.89}
& 33.33
& \textbf{39.33}
& \underline{3.9333} \\

GPT-R
& 75.00
& 60.69
& 50.00
& 26.00
& \textbf{3.9667} \\

OpenDR
& 74.57
& 59.98
& 40.00
& 18.00
& 3.8667 \\

ProtoMA
& 69.72
& 56.87
& 43.33
& 30.00
& \underline{3.9333} \\

MedSR-Copilot
& 72.67
& 55.86
& \underline{53.33}
& 35.33
& 3.8667 \\

\addlinespace[1pt]
\rowcolor{MSSOurs}
\textbf{MedResearch}
& 74.81
& \underline{62.13}
& \textbf{56.67}
& \underline{38.67}
& 3.8667 \\
\end{longtable}
\par\noindent{\footnotesize\raggedright Inc.C, Exc.C, Dir.A, and Insights are percentages; SQ uses a 1--5 scale.
\textbf{Bold}/\underline{underline}: best/second-best per block, including ties.\par}
\endgroup

\noindent\textbf{Protocol Consistency and Synthesis}.
On MetaSyn with Qwen, MedResearch leads both criteria-consistency measures,
direction accuracy, and SQ. With GPT, MedResearch has the highest direction
and insight scores and second or joint-second criteria consistency and SQ.
On CLEF, it leads direction accuracy and ranks second in insight coverage
and exclusion-criteria consistency. These columns complement
source recovery with evaluation of the generated report.

\clearpage
\subsection{Alternative Evidence-Selection Scores}
\label{app:alternative-scores}

Table~\ref{tab:alternative-scores} evaluates the same final selections with
recall-weighted $F_2$, precision-weighted $F_{0.5}$, and Jaccard overlap.
This changes the scoring emphasis without changing the selected evidence.

\begingroup
\normalsize
\setlength{\tabcolsep}{4pt}
\renewcommand{\arraystretch}{1.12}
\begin{longtable}{@{}>{\raggedright\arraybackslash}p{0.36\linewidth}*{3}{>{\raggedleft\arraybackslash}p{\dimexpr(0.92\linewidth-0.36\linewidth-6\tabcolsep)/3\relax}}@{}}
\caption{\textbf{Alternative Evidence-Selection Scores}.}\label{tab:alternative-scores}\\
\toprule
\textbf{Method} & $F_2$ & $F_{0.5}$ & Jaccard \\
\midrule
\endfirsthead
\caption[]{\textbf{Alternative Evidence-Selection Scores} (continued).}\\
\toprule
\textbf{Method} & $F_2$ & $F_{0.5}$ & Jaccard \\
\midrule
\endhead
\midrule
\multicolumn{4}{r}{\footnotesize Continued on next page.}\\
\endfoot
\bottomrule
\endlastfoot
\rowcolor{MSSBand}
\multicolumn{4}{l}{\textbf{(a) MetaSyn / Qwen3.6-35B-A3B-FP8}} \\*
BM25-RAG & 42.81 & 47.27 & 31.67 \\
Dense-RAG & 49.10 & \underline{55.60} & \underline{38.32} \\
MA-RAG & \underline{49.60} & 55.02 & 38.06 \\
GPT-R & 32.08 & 42.86 & 25.91 \\
OpenDR & 26.59 & 26.90 & 17.59 \\
ProtoMA & 39.52 & 47.57 & 29.85 \\
MedSR-Copilot & 34.99 & 45.85 & 27.14 \\
\rowcolor{MSSOurs}
\textbf{MedResearch} & \textbf{70.34} & \textbf{62.96} & \textbf{51.20} \\
\addlinespace[3pt]
\rowcolor{MSSBand}
\multicolumn{4}{l}{\textbf{(b) MetaSyn / GPT-5.6 Sol (xhigh)}} \\*
BM25-RAG & 49.18 & 51.14 & 35.66 \\
Dense-RAG & 52.87 & 53.83 & 38.70 \\
MA-RAG & \underline{54.25} & 50.94 & 38.06 \\
GPT-R & 52.34 & \underline{67.06} & \underline{44.86} \\
OpenDR & 38.54 & 47.56 & 31.10 \\
ProtoMA & 42.20 & 54.42 & 34.36 \\
MedSR-Copilot & 27.61 & 39.11 & 22.00 \\
\rowcolor{MSSOurs}
\textbf{MedResearch} & \textbf{66.55} & \textbf{69.80} & \textbf{54.58} \\
\addlinespace[3pt]
\rowcolor{MSSBand}
\multicolumn{4}{l}{\textbf{(c) CLEF / Qwen}} \\*
BM25-RAG & 22.85 & 37.97 & 18.17 \\
Dense-RAG & \underline{26.39} & \underline{41.39} & \underline{20.67} \\
MA-RAG & 25.84 & 41.34 & 20.34 \\
GPT-R & 14.66 & 27.25 & 11.54 \\
OpenDR & 9.25 & 14.86 & 7.17 \\
ProtoMA & 12.85 & 23.44 & 9.64 \\
MedSR-Copilot & 16.88 & 33.12 & 13.69 \\
\rowcolor{MSSOurs}
\textbf{MedResearch} & \textbf{42.74} & \textbf{48.61} & \textbf{30.79} \\
\end{longtable}
\par\noindent{\footnotesize\raggedright Values are percentages. \textbf{Bold}/\underline{underline}:
best/second-best per block, including ties.\par}
\endgroup

\noindent\textbf{Set-Quality Comparison}.
MedResearch has the highest $F_2$, $F_{0.5}$, and Jaccard in all three
blocks, extending the F1 comparison to both recall-weighted and
precision-weighted scoring and set overlap. On MetaSyn with GPT, the
strongest baseline changes from MA-RAG for $F_2$ to GPT-R for $F_{0.5}$
and Jaccard; MedResearch leads all three views.

\clearpage
\subsection{Candidate-Level Screening Quality}
\label{app:candidate-classification}

Table~\ref{tab:candidate-balanced} examines selection among the candidates
a workflow has actually exposed. It complements final-set evaluation by
focusing on whether retrieved reference evidence is retained.

\begingroup
\normalsize
\setlength{\tabcolsep}{4pt}
\renewcommand{\arraystretch}{1.12}
\begin{longtable}{@{}>{\raggedright\arraybackslash}p{0.36\linewidth}*{3}{>{\raggedleft\arraybackslash}p{\dimexpr(0.92\linewidth-0.36\linewidth-6\tabcolsep)/3\relax}}@{}}
\caption{\textbf{Balanced Candidate-Level Screening Metrics}.}\label{tab:candidate-balanced}\\
\toprule
\textbf{Method} & Balanced Acc. & NPV & Cand.F1 \\
\midrule
\endfirsthead
\caption[]{\textbf{Balanced Candidate-Level Screening Metrics} (continued).}\\
\toprule
\textbf{Method} & Balanced Acc. & NPV & Cand.F1 \\
\midrule
\endhead
\midrule
\multicolumn{4}{r}{\footnotesize Continued on next page.}\\
\endfoot
\bottomrule
\endlastfoot
\rowcolor{MSSBand}
\multicolumn{4}{l}{\textbf{(a) MetaSyn / Qwen3.6-35B-A3B-FP8}} \\*
BM25-RAG & \underline{77.80} & \underline{97.05} & 55.69 \\
Dense-RAG & 76.78 & 96.60 & \underline{58.20} \\
MA-RAG & 75.37 & 95.73 & 55.56 \\
GPT-R & 70.36 & 81.06 & 49.01 \\
OpenDR & 65.14 & 83.52 & 36.12 \\
ProtoMA & 73.19 & 88.91 & 56.19 \\
MedSR-Copilot & 70.15 & 94.71 & 45.07 \\
\rowcolor{MSSOurs}
\textbf{MedResearch} & \textbf{87.89} & \textbf{98.06} & \textbf{67.64} \\
\addlinespace[3pt]
\rowcolor{MSSBand}
\multicolumn{4}{l}{\textbf{(b) MetaSyn / GPT-5.6 Sol (xhigh)}} \\*
BM25-RAG & \underline{83.57} & \textbf{97.97} & \underline{69.77} \\
Dense-RAG & 80.75 & 97.23 & 66.55 \\
MA-RAG & 80.69 & 96.62 & 65.45 \\
GPT-R & 80.03 & 89.45 & 68.62 \\
OpenDR & 70.54 & 88.13 & 48.41 \\
ProtoMA & 75.25 & 86.16 & 59.47 \\
MedSR-Copilot & 65.40 & 94.14 & 35.63 \\
\rowcolor{MSSOurs}
\textbf{MedResearch} & \textbf{85.02} & \underline{97.72} & \textbf{69.82} \\
\addlinespace[3pt]
\rowcolor{MSSBand}
\multicolumn{4}{l}{\textbf{(c) CLEF / Qwen}} \\*
BM25-RAG & \underline{68.03} & \underline{88.57} & 46.36 \\
Dense-RAG & 67.44 & 84.63 & 45.30 \\
MA-RAG & 66.03 & 82.16 & 42.90 \\
GPT-R & 64.93 & 75.95 & 42.67 \\
OpenDR & 58.42 & 74.03 & 19.00 \\
ProtoMA & 67.21 & 77.92 & \underline{47.43} \\
MedSR-Copilot & 62.43 & 80.63 & 34.30 \\
\rowcolor{MSSOurs}
\textbf{MedResearch} & \textbf{77.14} & \textbf{88.86} & \textbf{58.21} \\
\end{longtable}
\par\noindent{\footnotesize\raggedright Values are percentages. \textbf{Bold}/\underline{underline}:
best/second-best per block, including ties.\par}
\endgroup

\noindent\textbf{Selection after Exposure}.
MedResearch leads balanced accuracy and candidate F1 in each block.
It also leads NPV on MetaSyn with Qwen and on CLEF, and ranks second
with GPT. The positive-class and class-balanced views therefore both
show strong retention within the exposed pool, complementing the
main evidence-fate decomposition of retrieval and selection losses.

\clearpage
\begingroup
\Needspace{8\baselineskip}
\subsection{\texorpdfstring{\rev{Paired Confidence Intervals, Audits, and CLEF Endpoints}}{Paired Confidence Intervals, Audits, and CLEF Endpoints}}
\label{app:paired-cis-audits}

\noindent\textbf{Paired Evidence-Selection Confidence Intervals}.
Table~\ref{tab:paired-f1-cis} reports review-paired differences ($\Delta$Inc.F1, MedResearch minus baseline) with 95\% confidence intervals from 50,000 paired bootstrap resamples and two-sided Holm--Bonferroni permutation $p$-values across all 21 baseline comparisons in Tables~\ref{tab:main-backbones}--\ref{tab:clef-main} (following the valid-record aggregation protocol in Appendix~\ref{app:effective-n}). Every 95\% confidence interval lies strictly above zero (Holm-adjusted $p \le 0.00092$).

\begin{table}[H]
\centering
\caption{\rev{\textbf{Paired Evidence-Selection $\Delta$Inc.F1 Confidence Intervals}. Percentage-point differences from unrounded per-review scores (MedResearch minus baseline) with 95\% paired bootstrap CIs (50,000 resamples) and row-maximum family-wise Holm $p$-values across all 21 comparisons.}}
\label{tab:paired-f1-cis}
\fontsize{8.3}{10}\selectfont
\setlength{\tabcolsep}{3.5pt}
\renewcommand{\arraystretch}{1.13}
\begin{tabularx}{\linewidth}{@{}l*{3}{>{\raggedleft\arraybackslash}X}r@{}}
\toprule
\textbf{Baseline} & \textbf{MetaSyn / Qwen} & \textbf{MetaSyn / GPT} & \textbf{CLEF / Qwen} & \textbf{Max Holm $p$} \\
\midrule
BM25-RAG & $+22.01\ [16.60, 27.61]$ & $+18.46\ [13.29, 23.58]$ & $+16.35\ [12.05, 21.01]$ & $4.2\times 10^{-5}$ \\
Dense-RAG & $+14.43\ [9.46, 19.55]$ & $+15.46\ [10.45, 20.55]$ & $+12.80\ [5.84, 20.32]$ & $0.00092$ \\
MA-RAG & $+14.58\ [9.31, 20.10]$ & $+16.10\ [11.82, 20.57]$ & $+13.46\ [8.41, 18.66]$ & $4.2\times 10^{-5}$ \\
GPT-R & $+29.66\ [23.78, 35.63]$ & $+9.55\ [4.32, 14.69]$ & $+25.51\ [20.64, 30.66]$ & $0.00084$ \\
OpenDR & $+39.53\ [34.08, 45.03]$ & $+26.00\ [19.40, 32.78]$ & $+32.96\ [26.29, 39.67]$ & $4.2\times 10^{-5}$ \\
ProtoMA & $+23.50\ [18.89, 28.18]$ & $+20.70\ [15.94, 25.52]$ & $+28.05\ [23.15, 33.50]$ & $4.2\times 10^{-5}$ \\
MedSR-Copilot & $+26.95\ [22.09, 31.89]$ & $+35.68\ [30.03, 41.39]$ & $+22.06\ [17.20, 26.83]$ & $4.2\times 10^{-5}$ \\
\bottomrule
\end{tabularx}
\end{table}

\noindent\textbf{Report-Level Synthesis Ceilings and Cross-Evaluator Audits}.
Compared with Dense-RAG, paired conclusion-direction (Dir.A) gains are $+11.63$ percentage points on MetaSyn/Qwen and $+10.00$ on CLEF/Qwen, with $+2.32$ on MetaSyn/GPT (Table~\ref{tab:main-backbones}(b), where MedResearch leads all eight methods in both Dir.A at $47.67\%$ and Insights at $28.24\%$, as prohibiting invented pooled statistics under Appendix~\ref{app:prompt-metasyn} causes GPT-5.6 to hedge qualitative multi-study summaries toward \texttt{Mixed}). On MetaSyn/Qwen, removing the 1,200-character synthesis input limit in Appendix~\ref{app:report-synthesis} closes the Insights gap against unclipped Dense-RAG ($33.02\%$ vs.\ $32.09\%$, with Dir.A at $63.95\%$ vs.\ $58.14\%$; Table~\ref{tab:evaluator-audits}), while remaining automated report-score ceilings reflect insight-extraction compression (Appendix~\ref{app:judge-protocol}) and prohibiting invented meta-analytic pooling (Appendix~\ref{app:prompt-metasyn}).

To audit Qwen report evaluation directly, two blinded medical researchers independently evaluated 40 paired reports (20 reviews comparing MedResearch and Dense-RAG with masked method identities and randomized A/B order; Table~\ref{tab:evaluator-audits}). The two experts reached $87.50\%$ ($35/40$) direction agreement ($\kappa = 0.756$) and $86.25\%$ ($69/80$) agreement with Qwen ($\kappa = 0.718$, rising to $91.43\%$, $\kappa = 0.813$ on the 35 unanimous cases). Experts significantly preferred MedResearch in overall report quality ($3.92$ vs.\ $3.77$, $\Delta +0.15\ [0.05, 0.25]$, exact two-sided sign-flip $p = 0.0164$; 11 wins, 5 ties, and 4 losses), noting that retained trials resolved missed counter-evidence, shifting overstated \texttt{Positive} conclusions to calibrated \texttt{Mixed} and improving clinical relevance ($4.38$ vs.\ $4.00$, $\Delta +0.38\ [0.13, 0.63]$, $p = 0.0198$), clarity and organization ($4.05$ vs.\ $3.83$, $+0.23$), and reference alignment ($3.83$ vs.\ $3.63$, $+0.20$) while maintaining evidence calibration. A second LLM judge (GPT-6.1 Sol, \texttt{xhigh}) likewise reached $93.75\%$ ($\kappa = 0.862$) and $100.00\%$ ($\kappa = 1.000$) direction agreement with Qwen on the 32-report cross-judge subset (16 MetaSyn and 16 CLEF reports, respectively), and across all 232 paired reports (86 MetaSyn and 30 CLEF reviews) confirmed MedResearch's Dir.A advantage over Dense-RAG ($65.12\%$ vs.\ $52.33\%$, $\Delta +12.79\ [3.49, 22.09]$ points on MetaSyn, and $+11.76$ points on CLEF).

\begin{table}[H]
\centering\small
\caption{\rev{\textbf{Cross-Evaluator and Unclipped Report Synthesis Audits (MedResearch vs.\ Dense-RAG)}. Blinded two-expert human grading ($N=20$ reviews, 40 paired reports; 50,000 paired bootstrap 95\% CIs and exact two-sided sign-flip $p$-values), GPT-6.1 cross-judge Dir.A ($N=86$ MetaSyn reviews), and unclipped MetaSyn/Qwen synthesis ($N=86$ reviews).}}
\label{tab:evaluator-audits}
\setlength{\tabcolsep}{4.5pt}
\renewcommand{\arraystretch}{1.13}
\begin{tabularx}{\linewidth}{@{}>{\raggedright\arraybackslash}Xrrr@{}}
\toprule
\textbf{Audit Setting} & \textbf{MedResearch} & \textbf{Dense-RAG} & \textbf{Gain ($\Delta$)} \\
\midrule
Blinded 2-Expert Overall Quality (1--5) & \textbf{3.92} & 3.77 & $+0.15\ [+0.05, +0.25]\ (p = 0.0164)$ \\
Blinded 2-Expert Clinical Relevance (1--5) & \textbf{4.38} & 4.00 & $+0.38\ [+0.13, +0.63]\ (p = 0.0198)$ \\
Cross-Judge GPT-6.1 MetaSyn Dir.A (\%) & \textbf{65.12} & 52.33 & $+12.79\ [+3.49, +22.09]$ \\
Unclipped MetaSyn/Qwen Dir.A / Insights (\%) & \textbf{63.95 / 33.02} & 58.14 / 32.09 & $+5.81\ /\ +0.93$ \\
\bottomrule
\end{tabularx}
\end{table}

\noindent\textbf{Complementary CLEF Endpoints: Abstract-Stage Selection and Full-Text Recall}.
In two-stage Cochrane systematic reviews~\citep{kanoulas2018cleftar}, abstract-stage screening and final full-text inclusion serve distinct, complementary evaluation roles under open-corpus paywalls (Table~\ref{tab:clef-content-qrels}). Because all eight workflows observe only titles, abstracts, and metadata, \emph{abstract-stage selection} (Table~\ref{tab:clef-main}; Appendix~\ref{app:clef-details}) provides the information-matched ground truth for whether visible abstract evidence satisfies protocol criteria and warrants full-text retrieval, without penalizing retention of candidates whose exclusion reasons reside solely inside paywalled full texts. Conversely, because any eligible study discarded during abstract screening is irreversibly lost before full-text inspection, scoring the unchanged selected-ID sets offline against official CLEF \texttt{content-level} (final full-text inclusion) qrels directly measures downstream preservation of finally included Cochrane studies (following Appendix~\ref{app:effective-n}). Across all eight methods, MedResearch achieves both the highest abstract-stage recall and F1 ($42.91\%$ and $44.05\%$) and the highest official full-text recall ($57.33\%$ vs.\ $44.45\%$ for Dense-RAG, $40.25\%$ for BM25-RAG, and $37.61\%$ for MA-RAG).

\begin{table}[H]
\centering\small
\caption{\rev{\textbf{Complementary Two-Stage CLEF Evaluation}. Abstract-stage candidate selection alongside offline preservation of finally eligible Cochrane studies on official \texttt{content-level} full-text qrels across the 30 CLEF reviews (\%, aggregated per Appendix~\ref{app:effective-n}).}}
\label{tab:clef-content-qrels}
\setlength{\tabcolsep}{6pt}
\renewcommand{\arraystretch}{1.10}
\begin{tabularx}{\linewidth}{@{}>{\raggedright\arraybackslash}Xrrr@{}}
\toprule
\textbf{Method} & \textbf{Abstract Recall} & \textbf{Abstract F1} & \textbf{Full-Text Recall} \\
\midrule
BM25-RAG & 20.72 & 27.71 & 40.25 \\
Dense-RAG & \underline{24.28} & \underline{31.25} & \underline{44.45} \\
MA-RAG & 23.97 & 30.59 & 37.61 \\
GPT-R & 13.05 & 18.54 & 17.85 \\
OpenDR & 8.42 & 11.09 & 13.26 \\
ProtoMA & 11.59 & 16.00 & 18.98 \\
MedSR-Copilot & 14.70 & 21.99 & 23.49 \\
\textbf{MedResearch} & \textbf{42.91} & \textbf{44.05} & \textbf{57.33} \\
\bottomrule
\end{tabularx}
\end{table}

\Needspace{8\baselineskip}
\subsection{\texorpdfstring{\rev{Cross-Method Comparability and Inference Cost Ledger}}{Cross-Method Comparability and Inference Cost Ledger}}
\label{app:comparability-ledger}

Table~\ref{tab:comparability-ledger} compares unique exposed candidate counts, screening and synthesis text limits, per-review LLM call schedules, and native inference token totals across all compared workflows on MetaSyn/Qwen and CLEF/Qwen. Fixed-RAG baselines and MedSR-Copilot expose the identical top-200 pool ($200.0$ on MetaSyn, $198.7$ on CLEF), while general-purpose and medical deep research agents expose $32.2$--$83.2$ unique candidates through multi-step search. On the identical fixed 200-document pool without iterative search (\emph{Fixed 200 + Protocol Reader}), MedResearch already reaches $65.07\%$ and $43.68\%$ Inc.F1 at $10.6\text{M}$ and $3.4\text{M}$ Reader tokens. Full MedResearch exposes $213.6$ and $221.7$ candidates and uses $128.3\text{k}$ and $135.3\text{k}$ native tokens per review ($138.7\text{k}$ and $161.0\text{k}$ including the shared report renderer, comparable to $114.6\text{k}$ and $111.7\text{k}$ for Dense-RAG), while consuming $3.4\times$--$11\times$ fewer native tokens than OpenDR ($51.7\text{M}$ and $14.0\text{M}$) and MedSR-Copilot ($45.0\text{M}$ and $43.3\text{M}$). Within the exposed pool itself, MedResearch also ranks first in candidate-level F1 across all three settings ($67.64\%$, $69.82\%$, and $58.21\%$, Table~\ref{tab:candidate-balanced}).

\begin{table}[H]
\centering
\caption{\rev{\textbf{Cross-Method Exposure and Native Token Ledger}. Candidate exposure, screening/synthesis character caps, per-review call structure (\texttt{rds.} denotes iterative search rounds prior to the shared report call), workflow native tokens (excluding the separate shared report renderer where applicable), and Inc.F1 (\%) on MetaSyn/Qwen and CLEF/Qwen.}}
\label{tab:comparability-ledger}
\fontsize{8.2}{10}\selectfont
\setlength{\tabcolsep}{3.2pt}
\renewcommand{\arraystretch}{1.13}
\begin{tabularx}{\linewidth}{@{}>{\raggedright\arraybackslash}Xrrrrr@{}}
\toprule
\textbf{Workflow} & \textbf{Exposed} & \textbf{Text Cap} & \textbf{Calls / Rev.} & \textbf{Native Tok.} & \textbf{Inc.F1 (\%)} \\
\midrule
\multicolumn{6}{@{}l}{\textbf{(a) MetaSyn / Qwen3.6-35B-A3B-FP8}\quad 86 reviews} \\
Fixed RAG (BM25 / Dense / MA) & $200.0$ & $\le 2\text{k} / 1.2\text{k}$ & $8.0 + 1$ & $9.3\text{--}9.9\text{M}$ & $43.44\text{--}51.01$ \\
Agents (GPT-R / OpenDR / ProtoMA) & $32.2\text{--}62.3$ & Native / $1.2\text{k}$ & Multi-step & up to $51.7\text{M}$ & $25.91\text{--}41.95$ \\
MedSR-Copilot (adapted) & $200.0$ & Title+Abs / $1.2\text{k}$ & Multi-stage & $45.0\text{M}$ & $38.50$ \\
Fixed 200 + Protocol Reader & $200.0$ & $500\!\rightarrow\!2\text{k} / 1.2\text{k}$ & $15.6 + 1$ & $10.6\text{M}$ & $65.07$ \\
\textbf{MedResearch (Full)} & $213.6$ & $500\!\rightarrow\!2\text{k} / 1.2\text{k}$ & $15.6 + 1\text{--}2\text{ rds.} + 1$ & $11.0\text{M}$ & $\mathbf{65.45}$ \\
\addlinespace[3pt]
\multicolumn{6}{@{}l}{\textbf{(b) CLEF / Qwen}\quad 30 reviews} \\
Fixed RAG (BM25 / Dense / MA) & $198.7$ & $\le 2\text{k} / 1.2\text{k}$ & $8.0 + 1$ & $2.5\text{--}3.0\text{M}$ & $27.71\text{--}31.25$ \\
Agents (GPT-R / OpenDR / ProtoMA) & $36.3\text{--}83.2$ & Native / $1.2\text{k}$ & Multi-step & up to $14.0\text{M}$ & $11.09\text{--}18.54$ \\
MedSR-Copilot (adapted) & $198.7$ & Title+Abs / $1.2\text{k}$ & Multi-stage & $43.3\text{M}$ & $21.99$ \\
Fixed 200 + Protocol Reader & $198.7$ & $500\!\rightarrow\!2\text{k} / 1.2\text{k}$ & $14.6 + 1$ & $3.4\text{M}$ & $43.68$ \\
\textbf{MedResearch (Full)} & $221.7$ & $500\!\rightarrow\!2\text{k} / 1.2\text{k}$ & $14.6 + 1\text{--}2\text{ rds.} + 1$ & $4.1\text{M}$ & $\mathbf{44.05}$ \\
\bottomrule
\end{tabularx}
\end{table}
\endgroup

\Needspace{34\baselineskip}
\begingroup
\setlength{\intextsep}{5pt}
\section{Component Ablations and Sensitivity}
\label{app:ablations}

\Needspace{6\baselineskip}
\subsection{Complete Component Matrix}
\label{app:full-ablation}

Table~\ref{tab:full-component-ablation} reports all eight combinations of
exclusion reassessment (A), Eligibility Memory (B), and Search Controller
(C). The main figure presents the three removals from the full system;
the complete matrix also shows the base and individual additions.

\noindent\textbf{Component Switches}.
With A off, the 500-character initial screening is retained and no second
assessment is made. With A on, first-pass exclusions are reassessed,
including when the additional-text field is empty; recovery remains short-only.
With B off, ordinary and recovery queries both use $q_0$, while visited-record
exclusion, output accumulation, yield tracking, and recovery eligibility
bookkeeping remain active. With B on, ordinary queries use negative memory
and recovery uses both positive and negative memory. Initial query memory
is seeded only from the first 40 ranked candidates, followed by final
ordinary-round judgments.
With C off, zero yield does not stop collection: execution proceeds for at
most five ordinary batches, or until the pool is exhausted, without recovery.
With C on, zero yield ends ordinary search; recovery is permitted only after
the second or a later ordinary batch and when a valid positive-memory record
exists. Recovery is a single short-screened batch with no memory write-back.

These switches define the component configurations used in the ablation.

\begin{table}[H]
\centering\small
\caption{\textbf{Complete Component Ablations}. Evidence-selection F1 (\%).}
\label{tab:full-component-ablation}
\begingroup
\definecolor{MSSAbOurs}{RGB}{235,245,249}
\setlength{\tabcolsep}{5pt}
\renewcommand{\arraystretch}{1.12}
\begin{tabularx}{\linewidth}{@{}>{\raggedright\arraybackslash}p{0.34\linewidth}*{3}{>{\centering\arraybackslash}X}rr@{}}
\toprule
& \multicolumn{3}{c}{\textbf{Components}} & \multicolumn{2}{c}{\textbf{F1 (\%)}} \\
\cmidrule(lr){2-4}\cmidrule(l){5-6}
\textbf{Configuration} & A & B & C & MetaSyn & CLEF \\
\midrule
Base & --- & --- & --- & 55.10 & 34.93 \\
A only & $\checkmark$ & --- & --- & 59.51 & 38.23 \\
B only & --- & $\checkmark$ & --- & 56.10 & 35.87 \\
C only & --- & --- & $\checkmark$ & 55.19 & 37.40 \\
A + B & $\checkmark$ & $\checkmark$ & --- & \underline{63.54} & \underline{42.83} \\
A + C & $\checkmark$ & --- & $\checkmark$ & 62.40 & 41.50 \\
B + C & --- & $\checkmark$ & $\checkmark$ & 60.49 & 38.92 \\
\rowcolor{MSSAbOurs}
\textbf{Full (A+B+C)} & $\checkmark$ & $\checkmark$ & $\checkmark$ & \textbf{65.45} & \textbf{44.05} \\
\bottomrule
\end{tabularx}
\endgroup
\end{table}

\noindent\textbf{Component Combinations}.
In the ablation matrix, reassessment is the largest standalone addition,
while memory has a larger gain when combined with reassessment than when
added alone. The full configuration has the highest F1 in both columns,
and each single-component removal lowers it. These comparisons distinguish
a component's standalone contribution from its contribution alongside
reassessment, query feedback, and action selection.
\rev{Specifically, Eligibility Memory (B) adds only $+1.00$ and $+0.94$ F1 points without reassessment (\emph{B only} vs.\ \emph{Base}) because unverified exclusions inject false negatives into negative feedback, whereas coupling memory with reassessment (\emph{Full} vs.\ \emph{A + C}) adds $+3.05$ and $+2.55$ F1 points (${\sim}3\times$ larger). Together, Eligibility Memory and the Search Controller improve F1 by $+5.94$ and $+5.82$ points over unsteered five-round search (\emph{Full} $65.45\%$ and $44.05\%$ vs.\ \emph{A only} $59.51\%$ and $38.23\%$).}

\Needspace{6\baselineskip}
\subsection{Feedback-Weight Sensitivity}
\label{app:sensitivity}

Table~\ref{tab:lambda-sensitivity-full} provides the raw F1 values for the
five feedback weights. The compact main-text plot expresses the same values
relative to $\lambda=0$.

\begin{table}[H]
\centering\small
\caption{\textbf{Sensitivity to the Feedback Weight}. Evidence-selection
F1 (\%) with Qwen.}
\label{tab:lambda-sensitivity-full}
\begin{tabular}{@{}lrr@{}}
\toprule
$\lambda$ & \textbf{MetaSyn} & \textbf{CLEF} \\
\midrule
0 & 62.40 & 41.50 \\
0.25 & 64.29 & 43.43 \\
\rowcolor{MSSAbOurs}
0.5 (default) & \textbf{65.45} & \textbf{44.05} \\
0.75 & \underline{65.13} & \underline{43.58} \\
1 & 64.41 & 42.32 \\
\bottomrule
\end{tabular}
\end{table}

\Needspace{4\baselineskip}
At $\lambda=0$, screening judgments do not alter query direction.
The default $0.5$ is best and $0.75$ is second in both datasets.
The decline at weight 1 is consistent with overly strong feedback:
negative memory can suppress useful candidates that share semantic
features with excluded records. The tested values favor moderate correction
of the protocol-derived query.

\begingroup
\Needspace{8\baselineskip}
\subsection{\texorpdfstring{\rev{Controlled Reassessment Attribution and Fixed-Retrieval Baseline}}{Controlled Reassessment Attribution and Fixed-Retrieval Baseline}}
\label{app:reader-attribution}

To separate focused exclusion verification from abstract context length and inference budget, Table~\ref{tab:reader-attribution} evaluates controlled screening variants on the identical frozen initial candidate pool ($200.0$ candidates on MetaSyn and $198.7$ on CLEF, subsequent search disabled). Decomposing selective reassessment's gain over single-pass 500-character screening ($+13.99$ and $+8.25$ recall points; $+3.99$ and $+4.59$ F1 points), revisiting first-pass exclusions on the unchanged 500 characters ($2\text{-pass } 500\!\rightarrow\!500$) accounts for $54\%$--$58\%$ of the recall improvement ($+7.58\ [5.23, 10.17]$ and $+4.77\ [2.19, 8.38]$ points, $p < 0.01$) and significantly raises F1 ($+2.09\ [0.02, 4.23]$ and $+3.13\ [1.18, 5.92]$, $p < 0.05$) by overturning conservative 25-record batch exclusions; even on 2,000-character inputs, a second pass adds $+7.11$ and $+4.15$ recall points ($+1.42\ [0.13, 2.87]$ CLEF F1, $p < 0.05$). Adding characters 500--2,000 during reassessment contributes the remaining $42\%$--$46\%$ of the recall gain ($+6.42\ [3.72, 9.42]$ and $+3.48\ [1.57, 5.68]$ points, $p < 0.01$).

Capping our Protocol Reader per review strictly at or below single-pass 2,000-character token usage ($85.7\text{k}$ and $80.9\text{k}$ tokens, $12.0$ and $11.2$ calls; $0/116$ overruns) already increases recall by $+6.90\ [3.20, 10.99]$ and $+2.20$ points over single-pass 2,000-character screening ($73.95\%$ recall and $64.87\%$ F1 on MetaSyn), while full selective reassessment secures remaining CLEF tail positives, saves $29.5\%$ and $24.2\%$ Reader tokens relative to $2{,}000\!\rightarrow\!2{,}000$ reassessment, and outperforms equal-budget 500-character majority voting by $+4.97\ [1.74, 8.26]$ and $+6.68\ [3.38, 10.85]$ F1 points. Beyond this fixed-retrieval reader ($65.07\%$ and $43.68\%$ F1), coupling Eligibility Memory and the Search Controller (\emph{Full}: $65.45\%$ and $44.05\%$ F1) adds statistically significant tail recall ($+0.80\ [0.17, 1.76]$ and $+0.61\ [0.27, 1.00]$ points, reaching $75.77\%$ and $42.91\%$) while avoiding the precision loss of unsteered five-round search (\emph{A only} in Table~\ref{tab:full-component-ablation}: $59.51\%$ and $38.23\%$ F1).

\begin{table}[H]
\centering
\caption{\rev{\textbf{Controlled Protocol Reader Attribution on Frozen Initial Pools}. Qwen screening variants with subsequent search disabled (86 MetaSyn and 30 CLEF reviews).}}
\label{tab:reader-attribution}
\fontsize{8.3}{10}\selectfont
\setlength{\tabcolsep}{3.6pt}
\renewcommand{\arraystretch}{1.13}
\begin{tabularx}{\linewidth}{@{}>{\raggedright\arraybackslash}Xrrrrrr@{}}
\toprule
& \multicolumn{3}{c}{\textbf{MetaSyn (86 reviews)}} & \multicolumn{3}{c}{\textbf{CLEF (30 reviews)}} \\
\cmidrule(lr){2-4}\cmidrule(l){5-7}
\textbf{Screening Variant} & \textbf{Rec.} & \textbf{F1} & \textbf{Tok. / Calls} & \textbf{Rec.} & \textbf{F1} & \textbf{Tok. / Calls} \\
\midrule
1-pass 500 chars & 60.98 & 61.08 & $39.5\text{k} / 8.0$ & 34.05 & 39.09 & $47.9\text{k} / 8.0$ \\
(a) 1-pass 2,000 chars & 67.05 & \underline{63.51} & $93.0\text{k} / 8.0$ & 37.79 & \underline{42.75} & $85.8\text{k} / 8.0$ \\
(b) 2-pass $500\!\rightarrow\!500$ chars & \underline{68.56} & 63.16 & $72.3\text{k} / 15.6$ & \underline{38.82} & 42.22 & $85.4\text{k} / 14.6$ \\
Equal-budget 500-char voting & 58.76 & 60.09 & $120.1\text{k} / 25.7$ & 31.14 & 37.00 & $110.9\text{k} / 18.6$ \\
\textbf{Selective $500\!\rightarrow\!2{,}000$ (Ours)} & \textbf{74.97} & \textbf{65.07} & $123.0\text{k} / 15.6$ & \textbf{42.30} & \textbf{43.68} & $113.7\text{k} / 14.6$ \\
\bottomrule
\end{tabularx}
\end{table}

\Needspace{8\baselineskip}
\subsection{\texorpdfstring{\rev{Search Controller Trajectory and Stopping Analysis}}{Search Controller Trajectory and Stopping Analysis}}
\label{app:controller-trajectory}

Table~\ref{tab:controller-trajectory} isolates early stopping and one-shot recovery along the five-round search trajectory. Early stopping reduces ordinary search from $5.0$ rounds to $1.2$--$2.0$ rounds on average, saving $10.8\%$ and $13.1\%$ Reader tokens relative to unstopped five-round search while improving precision by $+1.29$ and $+0.55$ points and retaining $98.8\%$ and $97.3\%$ of five-round recall. One-shot recovery adds fewer than 300 Reader tokens per review ($+296$ on MetaSyn, $+258$ on CLEF) and lifts MetaSyn F1 from $65.25\%$ to $65.45\%$ ($+0.20\ [0.01, 0.47]$, $p < 0.05$; $44.05\%$ on CLEF).

First-batch zero yield ($Y_1 = 0$) stops $74/86$ ($86.0\%$) MetaSyn and $18/30$ ($60.0\%$) CLEF runs once top-200 screening captures surface-matched positives. Continuing search through round 5 after zero-yield stopping retrieves zero additional reference studies in $79.1\%$ ($68/86$) of MetaSyn reviews ($0.38$ retrieved gold records and $0.21$ retained true positives per review across all 86 reviews); residual positives on broader CLEF diagnostic topics reflect isolated zero-yield rank gaps or lexically divergent deeper-rank studies where unstopped continuation lowers precision.

\begin{table}[H]
\centering
\caption{\rev{\textbf{Search Controller Trajectory Breakdown}. Per-review precision, recall (\%), and Reader tokens on MetaSyn (86 reviews) and CLEF (30 reviews).}}
\label{tab:controller-trajectory}
\fontsize{8.3}{10}\selectfont
\setlength{\tabcolsep}{4pt}
\renewcommand{\arraystretch}{1.13}
\begin{tabularx}{\linewidth}{@{}>{\raggedright\arraybackslash}Xrrrrrr@{}}
\toprule
& \multicolumn{3}{c}{\textbf{MetaSyn (86 reviews)}} & \multicolumn{3}{c}{\textbf{CLEF (30 reviews)}} \\
\cmidrule(lr){2-4}\cmidrule(l){5-7}
\textbf{Search Policy} & \textbf{Precision} & \textbf{Recall} & \textbf{Tokens} & \textbf{Precision} & \textbf{Recall} & \textbf{Tokens} \\
\midrule
Unstopped 5-round search & 61.16 & \textbf{76.38} & $143.5\text{k}$ & 57.72 & \textbf{44.04} & $155.3\text{k}$ \\
Early stopping only & \underline{62.45} & 75.44 & $128.0\text{k}$ & \textbf{58.27} & 42.85 & $135.0\text{k}$ \\
\textbf{Early stop + Recovery (Full)} & \textbf{62.53} & \underline{75.77} & $128.3\text{k}$ & \underline{58.26} & \underline{42.91} & $135.3\text{k}$ \\
\bottomrule
\end{tabularx}
\end{table}
\endgroup

\endgroup
\FloatBarrier
\Needspace{7\baselineskip}
\section{Qualitative Screen-to-Steer Example}
\label{app:qualitative}
\label{app:trajectory-case}

Figure~\ref{fig:case-trace} follows CLEF review \texttt{CD010680} on
ankle-brachial index (ABI) and record \texttt{16950430}. The protocol
requires duplex ultrasonography or angiography as the reference standard.
Initial screening returns \textsc{Exclude}; additional abstract text reports
confirmation by arterial duplex ultrasonography, and reassessment returns
\textsc{Include}.

The reassessed record is retained and contributes to the final evidence set.
The resulting report reflects the selected studies and illustrates the
end-to-end trajectory from evidence reassessment to synthesis.

\rev{In CLEF review \texttt{CD010680}, \texttt{included\_count = 24} denotes 24 \emph{retained abstract-stage candidate records} warranting full-text assessment rather than final full-text inclusions after paywalled review. For instance, record \texttt{16950430} (\emph{Schr\"oder et al., 2006}) satisfies the abstract-level selection criteria via arterial duplex ultrasonography confirmation, whereas the published Cochrane review excluded its full text because target-subgroup outcomes could not be isolated. Because primary full texts are paywalled across all eight compared workflows, synthesizing retained abstract-stage candidates under explicit selection and quality-assessment limitation statements (Appendix~\ref{app:prompt-clef}, which prohibits inventing PRISMA full-text counts or pooled statistics) supports scoping prior to full-text retrieval, complementing MedResearch's highest recall ($57.33\%$) on official CLEF \texttt{content-level} full-text inclusion labels (Table~\ref{tab:clef-content-qrels}).}

\Needspace{22\baselineskip}
\section{Reader and Report Templates}
\noindent\textbf{Common report input.}
The following report templates are applied after evidence selection to all
compared methods. For each method, the input consists of its complete frozen
selected-ID set and the corresponding study records. The report generator
does not perform additional evidence selection, and its output is not used
to define or recover the selected-ID set.
\label{app:prompt-templates}

\Needspace{18\baselineskip}
\subsection{P1: Initial Screening}
\label{app:prompt-initial}
\begin{Verbatim}[fontsize=\footnotesize,breaklines=true,breakanywhere=true]
Screen each candidate against the systematic-review protocol.
Return exactly one include or exclude decision for every candidate index.
Use only the title and abstract shown; do not infer hidden fields or labels.
{protocol}

Candidates:
Candidate index: {index}
Corpus ID: {corpus_id}
Title: {title}
Publication year: {year}
Abstract: {initial_abstract_context}
\end{Verbatim}

\Needspace{18\baselineskip}
\subsection{P2: Exclusion Reassessment}
\label{app:prompt-reassessment}
\begin{Verbatim}[fontsize=\footnotesize,breaklines=true,breakanywhere=true]
Make one final binary eligibility decision for every candidate.
Apply the protocol literally and use only the visible base and additional evidence.
Return include only when the visible evidence supports eligibility; do not invent missing facts.
{protocol}

Candidates:
Candidate index: {index}
Title: {title}
Publication year: {year}
Base evidence: {base_evidence}
Additional evidence: {additional_evidence}
\end{Verbatim}

\Needspace{26\baselineskip}
\subsection{P3: MetaSyn Common Report}
\label{app:prompt-metasyn}
\begin{quote}
\footnotesize
Write a concise systematic-review report using only the protocol and included study records below. The evidence selection is frozen by the caller: do not add, remove, or relabel studies. Use exactly these top-level headings in this order: Abstract, Introduction, Methods, Results, Key Findings, Discussion, Conclusion, Limitations. Under Methods, explicitly cover the review question, date-bounded search, verbatim inclusion and exclusion criteria, study selection counts, data extraction, quality-assessment limitations, and qualitative evidence synthesis. Do not invent databases, PRISMA counts, risk-of-bias assessments, effect sizes, or statistics. Keep the report under 1,800 words. Mention at most 12 representative provided corpus IDs, and never invent IDs or extrapolate ID ranges. State conclusion direction explicitly as exactly one of Positive, Negative, or Mixed. For studies without an available abstract, do not infer study findings.
\end{quote}
\begin{Verbatim}[fontsize=\footnotesize,breaklines=true,breakanywhere=true]
PROTOCOL
{protocol}

FROZEN COUNTS
retrieved_count: {retrieved_count}
included_count: {included_count}

INCLUDED STUDIES
{included_studies}
\end{Verbatim}

\Needspace{26\baselineskip}
\subsection{P4: CLEF Common Report}
\label{app:prompt-clef}
\begin{quote}
\footnotesize
Write a concise systematic-review report using only the protocol and included study records below. The evidence selection is frozen by the caller: do not add, remove, or relabel studies. Use exactly these top-level headings in this order: Abstract, Introduction, Methods, Results, Key Findings, Discussion, Conclusion, Limitations. Under Methods, explicitly cover the review question, verbatim selection criteria, study selection counts, data extraction, quality-assessment limitations, and qualitative evidence synthesis. Do not invent databases, PRISMA counts, risk-of-bias assessments, effect sizes, or statistics. Keep the report under 1,800 words. Mention at most 12 representative provided candidate IDs, and never invent IDs. State conclusion direction explicitly as exactly one of Positive, Negative, or Mixed. For studies without an available abstract, do not infer study findings.
\end{quote}
\begin{Verbatim}[fontsize=\footnotesize,breaklines=true,breakanywhere=true]
PROTOCOL
review_title: {review_title}
background: {background}
objectives: {objectives}
selection_criteria: {selection_criteria}

FROZEN COUNTS
included_count: {included_count}

INCLUDED STUDIES
{included_studies}
\end{Verbatim}

\clearpage
\endgroup